\documentclass[conference]{IEEEtran}
\IEEEoverridecommandlockouts

\usepackage{comment}
\usepackage{cite}
\usepackage{amsmath,amssymb,amsfonts}
\usepackage{dsfont}
\usepackage{algorithmic}
\usepackage{graphicx}
\usepackage{multirow}
\usepackage{textcomp}
\usepackage{xcolor}
\usepackage[hidelinks]{hyperref}

\def\BibTeX{{\rm B\kern-.05em{\sc i\kern-.025em b}
    \kern-.08em T\kern-.1667em\lower.7ex\hbox{E}
    \kern-.125emX}}

\begin{document}

\title{Mean-Field Variational Training of Bayesian
Convolutional Neural Networks
}


\author{
\IEEEauthorblockN{
Ahmed Sid-Ali\IEEEauthorrefmark{1},
Ioannis Lambadaris\IEEEauthorrefmark{2},
Yiqiang Q. Zhao\IEEEauthorrefmark{1},
Wei Sun\IEEEauthorrefmark{3}, and
Amirhossein Asgharnia\IEEEauthorrefmark{2}
}

\IEEEauthorblockA{
\IEEEauthorrefmark{1}School of Mathematics and Statistics\\
Carleton University, Ottawa, Ontario, Canada
}

\IEEEauthorblockA{
\IEEEauthorrefmark{2}Department of Systems and Computer Engineering\\
Carleton University, Ottawa, Ontario, Canada
}

\IEEEauthorblockA{
\IEEEauthorrefmark{3}Department of Mathematics and Statistics\\
Concordia University, Montreal, Quebec, Canada
}

\IEEEauthorblockA{
Emails: Ahmed.Sidali@carleton.ca;
\{amirhosseinasgharnia,ioannis\}@sce.carleton.ca;\\
zhao@math.carleton.ca; wei.sun@concordia.ca
}

}

\maketitle

\begin{abstract}
Variational inference is widely used to approximate intractable posterior distributions in Bayesian neural networks. However, the Monte Carlo estimation of gradients of the variational objective can make training computationally expensive. Motivated by recent developments in the mean-field analysis of Bayesian neural networks, we adapt the Minimal-VI training scheme introduced in \cite{Descours2023LawOL} to convolutional architectures. The underlying idea is to retain the leading-order contributions of the expected-loss gradient in the large-width regime, thereby reducing the computational cost of variational training. In particular, we consider a shallow Bayesian convolutional neural network for monocular depth estimation and compare standard Monte Carlo variational training with Minimal-VI. Numerical experiments on the NYU Depth v2 dataset show that Minimal-VI substantially reduces training time at the expense of a moderate increase in prediction error. Furthermore, we investigate how empirical measures of the variational parameters behave as network width increases, providing numerical evidence consistent with a common mean-field limit for the two training schemes. These findings highlight the potential of mean-field theory for designing computationally efficient variational training algorithms and motivate further theoretical investigation.
\end{abstract}


\section{Introduction}

Convolutional neural networks (CNNs) are widely used for learning from structured data through local connectivity and parameter sharing. Introducing a Bayesian approach to neural networks allows for the quantification of predictive uncertainty by treating network parameters as random variables. Unlike conventional neural networks, which typically rely on a single set of learned parameters, Bayesian neural networks (BNNs) perform predictive inference by marginalizing over the posterior distribution of the network parameters. Since exact Bayesian inference is
generally intractable, variational inference (VI) approximates the posterior within a tractable parametric family. However, standard Monte Carlo (MC) variational training, such as Bayes by Backprop \cite{pmlr-v37-blundell15}, requires repeated sampling to estimate expected-loss gradients, which can be computationally demanding, particularly for convolutional architectures. To address this problem, one might turn to mean-field theory, which originates from the study of large interacting particle systems (\textit{cf.} \cite{McKean66,Sznitman91}) and provides a mathematical framework for analyzing neural network training in the infinite-width regime \cite{chizat2018,mei2018,sirignano2020}. In particular, by interpreting neurons as interacting particles, the mean-field approach characterizes the evolution of their empirical distribution through a limiting nonlinear measure-valued equation. In this direction, Descours et al. \cite{Descours2023LawOL} established a law of large numbers for the variational training of two-layer BNNs. By introducing an appropriate width-dependent normalization of the Kullback--Leibler (KL) regularization term, they obtained a common mean-field limit for three stochastic gradient descent (SGD) schemes: idealized SGD, Bayes-by-Backprop SGD, and \textit{Minimal-VI}. The latter retains the leading-order gradient contributions and requires only two independent Gaussian
realizations per iteration, regardless of network width. 

In this work, we adapt Minimal-VI to a shallow Bayesian CNN for monocular depth estimation, which consists of inferring a dense depth map from a single RGB image. Monocular depth estimation is a fundamental task in
computer vision with applications in autonomous navigation, robotics, and augmented reality. Despite substantial advances in deep learning, the problem remains challenging because a single image does not uniquely determine the underlying scene geometry. Early deep-learning-based approaches to monocular depth estimation relied primarily on convolutional
architectures \cite{eigen2014,liu2015,laina2016}. Subsequent developments included self-supervised learning methods \cite{godard2017,godard2019},
which reduce the need for ground-truth depth maps, and transformer-based architectures \cite{ranftl2021,yang2024}, which capture long-range
spatial dependencies. While these developments have substantially improved
predictive accuracy, the inherent ambiguity of monocular depth estimation also motivates probabilistic approaches. In particular, Kendall and Gal
\cite{kendall2017} distinguished between epistemic uncertainty, associated with uncertainty in the model parameters, and aleatoric uncertainty, associated with the observations. Other probabilistic approaches include predictive depth distributions \cite{yang2024,liu2015} and conditional variational autoencoders \cite{xia2020}. More specifically, Rodriguez-Puigvert et al. \cite{rodriguez2022} investigated Bayesian approaches
to supervised monocular depth estimation, comparing Monte Carlo dropout and deep ensembles in terms of predictive accuracy and uncertainty estimation. The high-dimensional regression structure of monocular depth estimation provides a relevant setting for investigating alternative variational training schemes. By exploiting the mean-field structure of the
expected-loss gradient, we construct a computationally cheaper approximation and conjecture that MC and Minimal-VI training share a common mean-field limit. Using the NYU Depth v2 dataset \cite{silberman2012indoor}, we compare their predictive performance, computational cost, and the behavior of the empirical measures of their variational parameters as the network width increases. We further investigate their finite-width fluctuation behaviors, as well as the influence of network width, training-set size, and convolutional kernel dimensions on predictive performance. We also extend the proposed formulation to multi-scale Bayesian CNNs, in which convolutional kernels of different spatial dimensions interact through the common network prediction. The main contributions of this work are as follows:
\begin{itemize}
    \item Formulating variational training for Bayesian CNNs within a mean-field interacting particle framework.

    \item Adapting the Minimal-VI algorithm to Bayesian CNNs by exploiting the leading-order structure of the expected-loss gradient.

    \item Comparing MC and Minimal-VI training in terms of computational efficiency and predictive performance.

    \item Providing numerical evidence consistent with the conjecture of a common mean-field limit for the two training schemes and investigating their potentially different finite-width fluctuation behaviors.

    \item Extending the proposed formulation to multi-scale Bayesian CNNs and numerically investigating the influence of network width, training-set size, and convolutional kernel dimensions on predictive performance.
\end{itemize}

Our objective is not to pursue state-of-the-art predictive accuracy, but rather to investigate mean-field theory as a framework for designing computationally efficient variational training algorithms. The rigorous mathematical investigation of the mean-field limit and the associated fluctuations is deferred to future work.

\section{Mean-field CNN for depth estimation}

Let $\mathcal{D}=\{(x^j,y^j):1\leq j\leq n\}$ be a dataset of input images
$x^j\in\mathcal{X}\subseteq\mathbb{R}_+^{d_1\times d_2\times m}$ and corresponding depth maps $y^j\in\mathcal{Y}\subseteq\mathbb{R}_+^{d_1\times d_2}$, where $d_1,d_2$ denote the spatial dimensions and $m$ is the number of input channels. We consider a two-layer CNN with $N$ convolutional kernels $K^i\in\mathbb{R}^{d'\times d'\times m}$ followed by a pointwise activation function $\sigma:\mathbb{R}\to\mathbb{R}$.To simplify, let $d'$ be a positive odd integer satisfying $d'\leq\min(d_1,d_2)$. For any $x\in\mathcal{X}$, let $\widetilde{x}\in\mathbb{R}^{(d_1+2p)\times(d_2+2p)\times m}$ denote its zero-padded extension with padding width $p=(d'-1)/2$. The feature map associated with kernel $K^i$ is defined by
\begin{equation}
h(K^i,x)_{u,v}
=
\sigma\bigg(
\sum_{c=1}^{m}
\sum_{a=1}^{d'}
\sum_{b=1}^{d'}
K^i_{a,b,c}\,
\widetilde{x}_{u+a-1,v+b-1,c}
\bigg),
\label{h-func}
\end{equation}
for $1\leq u\leq d_1$ and $1\leq v\leq d_2$. We adopt the cross-correlation convention for convolution. Each hidden unit has a scalar output weight $w^i\in\mathbb{R}$. Define
\begin{equation}
s(K,w,x)=w\,h(K,x).
\label{s-func}
\end{equation}
By omitting the bias terms, the network output is given by
\begin{equation}
f^N(\mathbf{K},\mathbf{W},x)
=
\frac{1}{N}\sum_{i=1}^{N}s(K^i,w^i,x),
\label{network-output}
\end{equation}
where $\mathbf{K}=(K^1,\ldots,K^N)$ and $\mathbf{W}=(w^1,\ldots,w^N)$.

\subsection{Bayesian formulation}

Suppose that the parameters $K^i\in\mathbb{R}^{d'\times d'\times m}$ and $w^i\in\mathbb{R}$, $1\leq i\leq N$ are random variables endowed with prior distributions. One aims to infer their joint posterior distribution given the training data $\mathcal{D}$. Since exact posterior inference is generally intractable for neural networks, we adopt a variational inference approach.

\subsubsection{Bayesian prior}

We assume a fully factorized Gaussian prior under which the convolutional kernels and output weights are mutually independent, with $K^i \sim \mathcal{N}
\left(m_{0,K},\sigma_{0,K}^2 I_{md'^2}\right)$, and $w^i \sim \mathcal{N}
\left(m_{0,W},\sigma_{0,W}^2\right)$, for $1\leq i\leq N$, where $m_{0,K}\in\mathbb{R}^{d'\times d'\times m}$, $m_{0,W}\in\mathbb{R}$, and
$\sigma_{0,K},\sigma_{0,W}>0$. Denoting the corresponding Gaussian densities by $P^1_{0,K}$ and $P^1_{0,W}$, the joint prior density is given by
\begin{equation}
P_0^N(\mathbf{K},\mathbf{W})=\prod_{i=1}^N P^1_{0,K}(K^i)P^1_{0,W}(w^i).
\label{eq:joint-prior}
\end{equation}

\subsubsection{Posterior distribution and variational formulation}

Assuming conditional independence of the observations given the network parameters and their corresponding inputs, the posterior density satisfies $p^N(\mathbf K,\mathbf W\mid\mathcal D)
\propto
P_0^N(\mathbf K,\mathbf W)
\prod_{j=1}^n p(y^j\mid x^j,\mathbf K,\mathbf W)$. Variational inference approximates this posterior by a distribution belonging to a parametric family $\mathcal Q^N=\{q_\theta^N:\theta\in\Theta^N\}$, where $\Theta^N$ denotes the variational parameter space. Minimizing the KL divergence from $q_\theta^N$ to the posterior is equivalent to maximizing the evidence lower bound (ELBO) $\mathrm{ELBO}_{\mathcal D}^N(\theta)=\sum_{j=1}^n
\mathbb E_{q_\theta^N}\left[\log p(y^j\mid x^j,\mathbf K,\mathbf W)\right]-\mathrm{KL}(q_\theta^N\|P_0^N)$. We consider a variational family that factorizes across hidden units, namely,
$q_\theta^N(\mathbf K,\mathbf W)=\prod_{i=1}^N q_{\theta^i}(K^i,w^i)$, where $\theta=(\theta^1,\ldots,\theta^N)$. By the factorization of the prior in \eqref{eq:joint-prior}, we obtain
\begin{equation}
\mathrm{KL}(q_\theta^N\|P_0^N)
=
\sum_{i=1}^N\mathrm{KL}(q_{\theta^i}\|P_0^1),
\label{KL-sum}
\end{equation}
where $P_0^1=P_{0,K}^1P_{0,W}^1$ denotes the joint prior density of a single hidden unit. In certain Bayesian neural networks, standard variational inference may lead to posterior collapse toward the prior in the large-width limit. To mitigate this phenomenon, the authors in \cite{Descours2023LawOL} introduced a regularized variational formulation involving a width-dependent normalization of the KL divergence. Following this approach, we define the regularized
variational objective for a single observation $(x^j,y^j)$ as
\begin{align}
\mathrm{ELBO}_{\mathrm{reg}}^N(\theta,x^j,y^j)
&=\mathbb E_{q_\theta^N}
\left[\log p(y^j\mid x^j,\mathbf K,\mathbf W)\right]
\nonumber\\
&\quad-\frac{1}{N}\mathrm{KL}(q_\theta^N\|P_0^N).
\label{eq:regularized-elbo}
\end{align}
The corresponding empirical objective is
\begin{equation}
\mathrm{ELBO}_{\mathrm{reg},\mathcal D}^N(\theta)
=
\frac{1}{n}\sum_{j=1}^n
\mathrm{ELBO}_{\mathrm{reg}}^N(\theta,x^j,y^j).
\label{eq:empirical-regularized-elbo}
\end{equation}
By \eqref{KL-sum}, the normalization $1/N$ makes the regularization term an average over hidden units, allowing it to remain of comparable order to the
data-fitting term under suitable conditions.

\subsubsection{Likelihood model}

We assume that, conditional on the input image and network parameters, the observed depth map satisfies $y^j\sim\mathcal{N}\left(
f^N(\mathbf K,\mathbf W,x^j),
\sigma_\varepsilon^2 I_{d_1d_2}
\right)$, where $\sigma_\varepsilon^2>0$ is fixed, and the covariance matrix is defined over the vectorized pixels. Up to an additive constant, the negative log-likelihood corresponds to the quadratic loss
\begin{equation}
\mathcal L(\widehat y,y)
=
\frac{1}{2\sigma_\varepsilon^2}
\|\widehat y-y\|_F^2,
\label{eq:loss-function}
\end{equation}
where $\|\cdot\|_F$ denotes the Frobenius norm. Consequently, up to an additive constant independent of $\theta$, one gets
\begin{align}
\mathrm{ELBO}_{\mathrm{reg}}^N(\theta,x^j,y^j)
&=-\mathbb E_{q_\theta^N}
\left[
\mathcal L(f^N(\mathbf K,\mathbf W,x^j),y^j)
\right]\nonumber\\
&\qquad-\frac{1}{N}
\mathrm{KL}(q_\theta^N\|P_0^N).
\label{eq:regularized-elbo-loss}
\end{align}

\subsubsection{Gaussian variational approximation}

We consider a factorized Gaussian variational family parameterized by $\theta=(\theta^1,\ldots,\theta^N)$, where $\theta^i=(\theta_K^i,\theta_W^i)$, with $\theta_K^i=(m_K^i,\rho_K^i)
\in\mathbb{R}^{d'\times d'\times m}\times\mathbb{R}$ and
 $\theta_W^i=(m_W^i,\rho_W^i)\in\mathbb{R}^2$. The variational density is given by
\begin{equation}
q_\theta^N(\mathbf K,\mathbf W)
=
\prod_{i=1}^N
q^1_{K,\theta^i}(K^i)q^1_{W,\theta^i}(w^i),
\label{eq:variational-density}
\end{equation}
where $q^1_{K,\theta^i}$ and $q^1_{W,\theta^i}$ are the Gaussian densities associated with $K^i \sim \mathcal{N}
\left(m_K^i,g(\rho_K^i)^2 I_{d'^2m}\right)$ and $w^i \sim \mathcal{N}
\left(m_W^i,g(\rho_W^i)^2\right)$, with $g(r)=\log(1+\exp(r))$. To differentiate the expected loss with respect to $\theta$, we employ the reparameterization trick \cite{blundell15}. Specifically, we define
\begin{align}
\psi_{\theta_K^i}(Z_K^i)
&=m_K^i+g(\rho_K^i)Z_K^i,\nonumber\\
\psi_{\theta_W^i}(Z_W^i)
&=m_W^i+g(\rho_W^i)Z_W^i,
\label{eq:reparameterization}
\end{align}
where $Z_K^i$ and $Z_W^i$ are mutually independent standard Gaussian random variables on $\mathbb{R}^{d'\times d'\times m}$ and $\mathbb{R}$,
with densities $\gamma^K$ and $\gamma^W$, respectively. Writing $\mathbf Z=(Z^1,\ldots,Z^N)$, with
$Z^i=(Z_K^i,Z_W^i)$, and defining
\begin{equation}
\phi(\theta^i,Z^i,x)
=
s\left(
\psi_{\theta_K^i}(Z_K^i),
\psi_{\theta_W^i}(Z_W^i),x
\right),
\label{eq:phi-function}
\end{equation}
the expected loss becomes
\begin{equation}
    \begin{split}
&\mathbb E_{q_\theta^N}
\left[\mathcal L(f^N(\mathbf K,\mathbf W,x^j),y^j)\right]\\
&\quad=
\mathbb E_{\mathbf Z}
\bigg[
\mathcal L\bigg(
\frac{1}{N}\sum_{i=1}^N
\phi(\theta^i,Z^i,x^j),y^j
\bigg)
\bigg].
\label{eq:reparameterized-loss}
 \end{split}
\end{equation}
Furthermore, by the factorization of the prior and variational distributions, the single-particle KL divergence is given by
\begin{equation}
\begin{split}
&\mathrm{KL}(q_{\theta^i}\|P_0^1)=\frac{1}{2}
\Bigg[d'^2m\left(\frac{g(\rho_K^i)^2}{\sigma_{0,K}^2}-1
-\log\frac{g(\rho_K^i)^2}{\sigma_{0,K}^2}
\right)\\
&\qquad\qquad\qquad\qquad+
\frac{\|m_K^i-m_{0,K}\|^2}{\sigma_{0,K}^2}
\Bigg], \\
&+\frac{1}{2}
\Bigg[\left(
\frac{g(\rho_W^i)^2}{\sigma_{0,W}^2}
-1
-\log\frac{g(\rho_W^i)^2}{\sigma_{0,W}^2}
\right)+
\frac{\|m_W^i-m_{0,W}\|^2}{\sigma_{0,W}^2}
\Bigg],
\end{split}
\label{eq:KL-split}
\end{equation}
where, $\|\cdot\|$ denotes the Euclidean norm after vectorization.

\section{Training by backpropagation}
\label{SGD-sec}

Let $(\Omega,\mathcal F,\mathbb P)$ be a probability
space and consider an online learning setting in which
$\{(x^j,y^j)\}_{j\geq 0}$ is an i.i.d.\ sequence with
a common distribution
$\pi\in\mathcal P(\mathcal X\times\mathcal Y)$.
We aim to maximize the regularized variational objective
introduced in \eqref{eq:regularized-elbo}.
To this end, we first consider the following idealized
stochastic gradient ascent dynamics:
\begin{equation}
\begin{split}
\theta_{j+1}
&=\theta_j+
\eta\nabla_\theta
\mathrm{ELBO}_{\mathrm{reg}}^N(\theta,x^j,y^j)
\big|_{\theta=\theta_j},
\\
&\qquad \theta_0\sim\mu_0^N,
\end{split}
\label{eq:idealized_sgd}
\end{equation}
where $\eta>0$ is a fixed learning rate and
$\mu_0^N\in\mathcal P(\Theta^N)$ denotes the distribution
of the initial variational parameters. At each iteration $j\geq 0$, the variational parameter vector is given by
$\theta_j=(\theta_j^1,\ldots,\theta_j^N)$, where $\theta_j^r=
(m_{K,j}^r,\rho_{K,j}^r,m_{W,j}^r,\rho_{W,j}^r)$, for $1\leq r\leq N$. By the factorization of the prior and variational distributions in \eqref{KL-sum}, we have
\begin{align*}
\nabla_{\theta^r}
\mathrm{KL}(q_\theta^N\|P_0^N)
&=
\sum_{i=1}^N
\nabla_{\theta^r}
\mathrm{KL}(q_{\theta^i}\|P_0^1)
\\
&=
\nabla_{\theta^r}
\mathrm{KL}(q_{\theta^r}\|P_0^1),
\end{align*}
where the last equality follows from the fact that the $i$th KL term depends only on $\theta^i$. Consequently, using \eqref{eq:regularized-elbo-loss}, the dynamics in \eqref{eq:idealized_sgd} can be expressed particlewise, for $1\leq r\leq N$ and
$j\geq 0$, as
\begin{equation}
\begin{split}
\theta_{j+1}^r
&=\theta_j^r-
\eta\nabla_{\theta_j^r}
\mathbb E_{q_{\theta_j}^N}
\left[
\mathcal L(f^N(\mathbf K,\mathbf W,x^j),y^j)
\right]\\
&\quad-
\frac{\eta}{N}
\nabla_{\theta_j^r}
\mathrm{KL}(q_{\theta_j^r}\|P_0^1).
\end{split}
\label{sgd-particle}
\end{equation}

These dynamics are idealized in the sense that the
gradients of the expected loss are evaluated exactly
with respect to the variational distribution.
The randomness at this stage arises from the online
sampling of the training observations and the
initialization of the variational parameters.
In the following, we derive explicit expressions
for the two gradient contributions in
\eqref{sgd-particle}.

\subsection{Gradient of the expected loss}
\label{subsec:expected-loss-gradient}

Using the quadratic loss in \eqref{eq:loss-function}
and the Gaussian reparameterization in
\eqref{eq:reparameterized-loss}, we obtain
\begin{align*}
&\mathbb E_{q_\theta^N}
\left[
\mathcal L(f^N(\mathbf K,\mathbf W,x),y)
\right]
\\
&=
\frac{1}{2\sigma_\varepsilon^2}
\mathbb E_{\mathbf Z}
\bigg[
\sum_{u,v}
\bigg(
\frac{1}{N}\sum_{i=1}^N
\phi_{u,v}(\theta^i,Z^i,x)-y_{u,v}
\bigg)^2
\bigg].
\end{align*}
Assuming sufficient regularity and integrability to
interchange differentiation and expectation, we have
\begin{align*}
&\nabla_{\theta^r}
\mathbb E_{q_\theta^N}
\left[
\mathcal L(f^N(\mathbf K,\mathbf W,x),y)
\right]
\\
&=
\frac{1}{2\sigma_\varepsilon^2}
\mathbb E_{\mathbf Z}
\bigg[
\sum_{u,v}
\nabla_{\theta^r}
\bigg(
\frac{1}{N}\sum_{i=1}^N
\phi_{u,v}(\theta^i,Z^i,x)-y_{u,v}
\bigg)^2
\bigg].
\end{align*}
Since $\phi_{u,v}(\theta^i,Z^i,x)$ depends only on
the variational parameters of particle $i$, one gets
\begin{align*}
&\nabla_{\theta^r}
\bigg(
\frac{1}{N}\sum_{i=1}^N
\phi_{u,v}(\theta^i,Z^i,x)-y_{u,v}
\bigg)=
\frac{1}{N}
\nabla_{\theta^r}
\phi_{u,v}(\theta^r,Z^r,x).
\end{align*}
Consequently, applying the chain rule yields
\begin{equation}
\begin{split}
&\nabla_{\theta^r}\mathbb E_{q_\theta^N}
\left[\mathcal L(f^N(\mathbf K,\mathbf W,x),y)\right]\\
&=\frac{1}{N\sigma_\varepsilon^2}
\mathbb E_{\mathbf Z}
\bigg[
\sum_{u,v}
\bigg(
\frac{1}{N}\sum_{i=1}^N
\phi_{u,v}(\theta^i,Z^i,x)-y_{u,v}
\bigg)\\
&\hspace{3cm}\times
\nabla_{\theta^r}\phi_{u,v}(\theta^r,Z^r,x)
\bigg].
\end{split}
\label{eq:expected-loss-gradient}
\end{equation}

It remains to compute the components of
$\nabla_{\theta^r}\phi_{u,v}(\theta^r,Z^r,x)$.
Recalling \eqref{h-func}, \eqref{s-func}, and
\eqref{eq:phi-function}, we have
\begin{align*}
\phi_{u,v}(\theta^r,Z^r,x)
&=
\psi_{\theta_W^r}(Z_W^r)
h_{u,v}(\psi_{\theta_K^r}(Z_K^r),x)
\\
&=
\psi_{\theta_W^r}(Z_W^r)
\sigma\left(
(\psi_{\theta_K^r}(Z_K^r)*\widetilde x)_{u,v}
\right),
\end{align*}
where $*$ denotes the cross-correlation operation
used in \eqref{h-func}.

\paragraph{Derivatives with respect to the kernel parameters}

By the chain rule, the gradient with respect to
$\theta_K^r=(m_K^r,\rho_K^r)$ is given by
\begin{align*}
\nabla_{\theta_K^r}\phi_{u,v}
&=
\psi_{\theta_W^r}(Z_W^r)
\sigma'\left(
(\psi_{\theta_K^r}(Z_K^r)*\widetilde x)_{u,v}
\right)
\\
&\quad\times
\nabla_{\theta_K^r}
(\psi_{\theta_K^r}(Z_K^r)*\widetilde x)_{u,v}.
\end{align*}
Using the Gaussian reparameterization $\psi_{\theta_K^r}(Z_K^r)
=m_K^r+g(\rho_K^r)Z_K^r$, and the linearity of the cross-correlation operation with respect to the kernel, we obtain
\begin{align*}
&(\psi_{\theta_K^r}(Z_K^r)*\widetilde x)_{u,v}=
(m_K^r*\widetilde x)_{u,v}
+
g(\rho_K^r)(Z_K^r*\widetilde x)_{u,v}.
\end{align*}
More explicitly,
\begin{align*}
&(\psi_{\theta_K^r}(Z_K^r)*\widetilde x)_{u,v}
\\
&=
\sum_{c=1}^{m}
\sum_{a=1}^{d'}
\sum_{b=1}^{d'}
\left(
(m_K^r)_{a,b,c}
+g(\rho_K^r)(Z_K^r)_{a,b,c}
\right)
\\
&\hspace{3cm}\times
\widetilde x_{u+a-1,v+b-1,c}.
\end{align*}
Therefore, $\nabla_{m_K^r}
(\psi_{\theta_K^r}(Z_K^r)*\widetilde x)_{u,v}=
\left(
\widetilde x_{u+a-1,v+b-1,c}
\right)_{a,b,c}$, and
\begin{align*}
&\partial_{\rho_K^r}
(\psi_{\theta_K^r}(Z_K^r)*\widetilde x)_{u,v}=
g'(\rho_K^r)(Z_K^r*\widetilde x)_{u,v}.
\end{align*}

Combining the above expressions yields
\begin{align}
\nabla_{m_K^r}\phi_{u,v}
&=
\psi_{\theta_W^r}(Z_W^r)
\sigma'\left(
(\psi_{\theta_K^r}(Z_K^r)*\widetilde x)_{u,v}
\right)
\nonumber\\
&\quad\times
\left(
\widetilde x_{u+a-1,v+b-1,c}
\right)_{a,b,c},
\label{eq:grad-phi-mK}\\
\nabla_{\rho_K^r}\phi_{u,v}
&=
\psi_{\theta_W^r}(Z_W^r)
\sigma'\left(
(\psi_{\theta_K^r}(Z_K^r)*\widetilde x)_{u,v}
\right)
\nonumber\\
&\quad\times
g'(\rho_K^r)(Z_K^r*\widetilde x)_{u,v}.
\label{eq:grad-phi-rhoK}
\end{align}

\paragraph{Derivatives with respect to the output-weight parameters}

Since the feature map
$h_{u,v}(\psi_{\theta_K^r}(Z_K^r),x)$ does not
depend on $\theta_W^r=(m_W^r,\rho_W^r)$, we have
\begin{align*}
\nabla_{\theta_W^r}\phi_{u,v}
&=
h_{u,v}(\psi_{\theta_K^r}(Z_K^r),x)
\nabla_{\theta_W^r}
\psi_{\theta_W^r}(Z_W^r).
\end{align*}
Moreover, recalling that $\psi_{\theta_W^r}(Z_W^r)
=m_W^r+g(\rho_W^r)Z_W^r$, we obtain
\[
\nabla_{\theta_W^r}\psi_{\theta_W^r}(Z_W^r)
=
\begin{pmatrix}
1\\
g'(\rho_W^r)Z_W^r
\end{pmatrix}.
\]
Consequently,
\begin{align}
\nabla_{m_W^r}\phi_{u,v}
&=
h_{u,v}(\psi_{\theta_K^r}(Z_K^r),x),
\label{eq:grad-phi-mW}\\
\nabla_{\rho_W^r}\phi_{u,v}
&=
g'(\rho_W^r)Z_W^r
h_{u,v}(\psi_{\theta_K^r}(Z_K^r),x).
\label{eq:grad-phi-rhoW}
\end{align}

Substituting
\eqref{eq:grad-phi-mK}--\eqref{eq:grad-phi-rhoW}
into \eqref{eq:expected-loss-gradient} gives
the four components of the expected-loss gradient
with respect to the variational parameters of
particle $r$.

\subsection{Gradient of the KL divergence}
\label{subsec:KL-gradient}

By the factorization of the prior and variational
distributions over the convolutional kernels and
output weights, the single-particle KL divergence
decomposes as
\begin{align*}
\mathrm{KL}(q_{\theta^r}\|P_0^1)=
\mathrm{KL}(q^1_{K,\theta^r}\|P_{0,K}^1)+
\mathrm{KL}(q^1_{W,\theta^r}\|P_{0,W}^1).
\end{align*}
Since the first term depends only on $\theta_K^r$
and the second only on $\theta_W^r$, their gradients
can be computed separately. Differentiating the Gaussian KL expression with respect to the variational means gives
\begin{align*}
\nabla_{m_K^r}
\mathrm{KL}(q_{\theta^r}\|P_0^1)
&=
\frac{m_K^r-m_{0,K}}{\sigma_{0,K}^2},
\\
\nabla_{m_W^r}
\mathrm{KL}(q_{\theta^r}\|P_0^1)
&=
\frac{m_W^r-m_{0,W}}{\sigma_{0,W}^2}.
\end{align*}

For the scale parameters, observe that, for any
$\sigma_0>0$,
\begin{align*}
&\frac{d}{d\rho}
\left(
\frac{g(\rho)^2}{\sigma_0^2}
-1-\log\frac{g(\rho)^2}{\sigma_0^2}
\right)
\\
&\qquad=
2g'(\rho)
\left(
\frac{g(\rho)}{\sigma_0^2}
-\frac{1}{g(\rho)}
\right).
\end{align*}
Consequently,
\begin{align*}
&\nabla_{\rho_K^r}
\mathrm{KL}(q_{\theta^r}\|P_0^1)
=
d'^2m\,g'(\rho_K^r)
\left(
\frac{g(\rho_K^r)}{\sigma_{0,K}^2}
-\frac{1}{g(\rho_K^r)}
\right),
\\
&\nabla_{\rho_W^r}
\mathrm{KL}(q_{\theta^r}\|P_0^1)=
g'(\rho_W^r)
\left(
\frac{g(\rho_W^r)}{\sigma_{0,W}^2}
-\frac{1}{g(\rho_W^r)}
\right).
\end{align*}

Combining the above expressions, the gradient
with respect to
$\theta^r=(m_K^r,\rho_K^r,m_W^r,\rho_W^r)$
is given by
\begin{equation}
\nabla_{\theta^r}
\mathrm{KL}(q_{\theta^r}\|P_0^1)
=
\begin{pmatrix}
\displaystyle
\frac{m_K^r-m_{0,K}}{\sigma_{0,K}^2}
\\[2ex]
\displaystyle
d'^2m\,g'(\rho_K^r)
\left(
\frac{g(\rho_K^r)}{\sigma_{0,K}^2}
-\frac{1}{g(\rho_K^r)}
\right)
\\[2ex]
\displaystyle
\frac{m_W^r-m_{0,W}}{\sigma_{0,W}^2}
\\[2ex]
\displaystyle
g'(\rho_W^r)
\left(
\frac{g(\rho_W^r)}{\sigma_{0,W}^2}
-\frac{1}{g(\rho_W^r)}
\right)
\end{pmatrix}.
\label{grad-KL}
\end{equation}

While the gradient of the KL divergence admits
a closed-form expression, the evaluation of the
expected-loss gradient in
\eqref{eq:expected-loss-gradient} generally requires
numerical approximation. We first consider its
standard Monte Carlo approximation before introducing
a computationally cheaper approximation based on
its mean-field structure.

\subsection{Monte Carlo approximation}
\label{MC-appr-sect}

The evaluation of the expected-loss gradient in \eqref{eq:expected-loss-gradient} involves integration with respect to the joint Gaussian distribution of $\mathbf Z=(Z^1,\ldots,Z^N)$, where $Z^i=(Z_K^i,Z_W^i)$, $1\leq i\leq N$. In general, this expectation cannot be evaluated
analytically, and we therefore resort to a Monte Carlo approximation. More precisely, we generate $B$ independent realizations
$\mathbf Z^\beta=(Z^{1,\beta},\ldots,Z^{N,\beta})$,
$1\leq\beta\leq B$, of $\mathbf Z$, where $Z^{i,\beta}=(Z_K^{i,\beta},Z_W^{i,\beta})$. The Gaussian pairs $Z^{i,\beta}$ are independent across both particle indices $i$ and sample indices
$\beta$. For any integrable function $F$ of $\mathbf Z$, the expectation can then be approximated by
\[
\mathbb E_{\mathbf Z}[F(\mathbf Z)]
\approx
\frac{1}{B}\sum_{\beta=1}^B F(\mathbf Z^\beta).
\]
Applying this approximation to
\eqref{eq:expected-loss-gradient} yields the Monte
Carlo gradient estimator
\begin{equation}
\begin{split}
&G_{\mathrm{MC}}^{r,N}(\theta,x,y)\\
&=\frac{1}{BN\sigma_\varepsilon^2}
\sum_{\beta=1}^B\sum_{u,v}
\bigg[
\bigg(
\frac{1}{N}\sum_{i=1}^N
\phi_{u,v}(\theta^i,Z^{i,\beta},x)-y_{u,v}
\bigg)\\
&\qquad\qquad\qquad\qquad\times
\nabla_{\theta^r}\phi_{u,v}(\theta^r,Z^{r,\beta},x)
\bigg].
\end{split}
\label{eq:MC-gradient}
\end{equation}
The four components of this estimator are obtained by substituting
\eqref{eq:grad-phi-mK}--\eqref{eq:grad-phi-rhoW} into \eqref{eq:MC-gradient}. For fixed $\theta$, $x$, and $y$, the estimator in \eqref{eq:MC-gradient} is unbiased, that is,
\begin{align}
&\mathbb E\left[
G_{\mathrm{MC}}^{r,N}(\theta,x,y)
\right]=
\nabla_{\theta^r}\mathbb E_{q_\theta^N}
\left[
\mathcal L(f^N(\mathbf K,\mathbf W,x),y)
\right].
\label{eq:MC-unbiasedness}
\end{align}
Moreover, under suitable integrability conditions, the strong law of large numbers implies that, for fixed $N$,
\begin{align*}
&G_{\mathrm{MC}}^{r,N}(\theta,x,y)\xrightarrow[B\to\infty]{\mathrm{a.s.}}
\nabla_{\theta^r}\mathbb E_{q_\theta^N}
\left[
\mathcal L(f^N(\mathbf K,\mathbf W,x),y)
\right].
\end{align*}

Replacing the expected-loss gradient in
\eqref{sgd-particle} by \eqref{eq:MC-gradient}
yields the Monte Carlo SGD dynamics, for
$1\leq r\leq N$ and $j\geq 0$,
\begin{equation}
\begin{split}
\theta_{j+1}^r
&=\theta_j^r-
\eta G_{\mathrm{MC}}^{r,N}(\theta_j,x^j,y^j)
\\
&\quad-
\frac{\eta}{N}
\nabla_{\theta_j^r}
\mathrm{KL}(q_{\theta_j^r}\|P_0^1),
\end{split}
\label{eq:MC-SGD}
\end{equation}
where fresh Gaussian samples, independent of the current variational parameters and training observation, are generated at each iteration. Each iteration of \eqref{eq:MC-SGD} requires $BN$ independent Gaussian pairs, each consisting of a Gaussian tensor with $md'^2$ independent
standard normal entries and a scalar standard normal random variable. Thus, the total number of independent scalar Gaussian variates generated
per iteration is $BN(md'^2+1)$. In addition to this sampling cost, the evaluation of the estimator requires computing the network prediction and its derivatives for each of the $B$ realizations of the network parameters. This motivates the investigation of an alternative gradient estimator that exploits the mean-field structure of the expected-loss gradient.

\section{Mean-field formulation}
\label{MF-sec}

\subsection{Empirical measure formulation}

The particlewise SGD dynamics \eqref{sgd-particle} induce interactions between the variational parameters through the network output. In particular, although the prior and variational distributions factorize across particles, the evolution of each particle
depends on the configuration of the entire system through the expected-loss gradient in
\eqref{eq:expected-loss-gradient}. Recalling that $\theta^i\in\Theta:=\mathbb R^{md'^2+3}$, we introduce the empirical measure of the variational parameters at iteration $j$ and its corresponding continuous-time rescaling:
\begin{equation}
\nu_j^N=\frac{1}{N}\sum_{i=1}^N\delta_{\theta_j^i},
\qquad
\mu_t^N=\nu_{\lfloor Nt\rfloor}^N.
\label{emp-meas}
\end{equation}
The $1/N$ scaling of both gradient contributions in \eqref{sgd-particle} motivates accelerating time by a factor of $N$ to capture nontrivial limiting
dynamics. For any $T>0$, the empirical measure-valued process $\mu^N=(\mu_t^N)_{t\in[0,T]}$ is a random element of the Skorokhod space
$\mathcal D([0,T];\mathcal P(\Theta))$, where $\mathcal P(\Theta)$ is endowed with the topology of weak convergence. In particular,
\[
\mu_t^N=\nu_j^N,\qquad
t\in
\left[\frac{j}{N},\frac{j+1}{N}\right)\cap[0,T],
\]
so that $\mu^N$ has piecewise-constant, right-continuous trajectories with left limits. Throughout this section, we write $\langle f,\mu\rangle=\int f\,d\mu$ for the
integration of a measurable function $f$ with respect to a measure $\mu$, whenever the integral is well defined. We also let $\gamma=\gamma^K\otimes\gamma^W$ denote the joint
distribution of the Gaussian pair $Z=(Z_K,Z_W)$.

\subsection{Mean-field decomposition of the expected-loss gradient}

For a given configuration $\theta=(\theta^1,\ldots,\theta^N)$, let
\[
\nu^N=\frac{1}{N}\sum_{i=1}^N\delta_{\theta^i}.
\]
The expected network prediction can then be expressed in terms of the empirical measure as
\begin{align*}
	\mathbb E_{q_\theta^N}
	[f^N_{u,v}(\mathbf K,\mathbf W,x)]&=\frac{1}{N}\sum_{i=1}^N\mathbb E_{Z\sim\gamma}
	[\phi_{u,v}(\theta^i,Z,x)]
	\\
	&=\langle\phi_{u,v}(\cdot,\cdot,x),\nu^N\otimes\gamma\rangle.
\end{align*}

By \eqref{eq:expected-loss-gradient} and the independence of $Z^i$ and $Z^r$ for $i\neq r$, the expected-loss gradient can be decomposed as follows:
\begin{equation}
	\begin{split}
		&\nabla_{\theta^r}\mathbb E_{q_\theta^N}
		[\mathcal L(f^N(\mathbf K,\mathbf W,x),y)]\\
		&=\frac{1}{N\sigma_\varepsilon^2}
		\sum_{u,v}
		\Big(
		\langle\phi_{u,v}(\cdot,\cdot,x),
		\nu^N\otimes\gamma\rangle-y_{u,v}
		\Big)\\
		&\qquad\qquad\qquad\times
		\langle\nabla_{\theta^r}
		\phi_{u,v}(\theta^r,\cdot,x),\gamma\rangle
		+\frac{1}{N^2}R^r(\theta^r,x),
	\end{split}
	\label{eq:MF-gradient-decomposition}
\end{equation}
where
\begin{equation}
	\begin{split}
		R^r(\theta^r,x)
		&=\frac{1}{\sigma_\varepsilon^2}
		\sum_{u,v}\operatorname{Cov}_{Z\sim\gamma}
		\Big(
		\phi_{u,v}(\theta^r,Z,x),\\
		&\hspace{2cm}
		\nabla_{\theta^r}\phi_{u,v}(\theta^r,Z,x)
		\Big),
	\end{split}
	\label{eq:MF-correction}
\end{equation}
with the covariance understood componentwise. The correction term arises from the dependence between the contribution of particle $r$ to the network prediction and its own derivative. Under suitable uniform moment bounds, the first term in \eqref{eq:MF-gradient-decomposition} is of order $N^{-1}$, whereas the covariance correction is of order $N^{-2}$. This decomposition motivates the gradient approximation underlying the Minimal-VI algorithm.

\subsection{Large-width behavior}

The decomposition in \eqref{eq:MF-gradient-decomposition} separates
the expected-loss gradient into two contributions. The first describes the interaction of particle $r$ with the entire system through the empirical measure $\nu^N$, whereas the second accounts for the correlation between the contribution of particle $r$ to the network prediction and its own derivative. By the Cauchy--Schwarz inequality, the correction term satisfies
\begin{align*}
\|R^r(\theta^r,x)\|
&\leq
\frac{1}{\sigma_\varepsilon^2}
\sum_{u,v}
\left(
\mathbb E_{Z\sim\gamma}
[|\phi_{u,v}(\theta^r,Z,x)|^2]
\right)^{1/2}
\\
&\quad\times
\left(
\mathbb E_{Z\sim\gamma}
[\|\nabla_{\theta^r}
\phi_{u,v}(\theta^r,Z,x)\|^2]
\right)^{1/2}.
\end{align*}
Thus, provided that the second moments on the right-hand side remain uniformly bounded as $N$ increases, the covariance correction in \eqref{eq:MF-gradient-decomposition} is of order $N^{-2}$ and is therefore negligible at the natural $1/N$ scale of the particle dynamics. In particular, under such moment bounds, one has
\begin{align*}
&N\nabla_{\theta^r}\mathbb E_{q_\theta^N}
[\mathcal L(f^N(\mathbf K,\mathbf W,x),y)]
\\
&=\frac{1}{\sigma_\varepsilon^2}
\sum_{u,v}
\Big(
\langle\phi_{u,v}(\cdot,\cdot,x),
\nu^N\otimes\gamma\rangle-y_{u,v}
\Big)
\\
&\hspace{2cm}\times
\langle\nabla_{\theta^r}
\phi_{u,v}(\theta^r,\cdot,x),\gamma\rangle
+\mathcal O(N^{-1}).
\end{align*}
This suggests that the large-width behavior of the particle dynamics is governed by the interaction through the empirical measure, rather than by the covariance correction associated with each particle. Motivated by this structure and the mean-field results established in \cite{Descours2023LawOL}, we conjecture that, under suitable assumptions,
for any $T>0$, the empirical measure-valued process $\mu^N$ converges in distribution towards a continuous measure-valued process $\bar\mu$ in $\mathcal D([0,T];\mathcal P(\Theta))$, endowed with the Skorokhod $J_1$ topology, where $\mathcal P(\Theta)$ carries the weak topology. The rigorous establishment of this convergence requires, in particular, appropriate moment estimates, tightness of the sequence of empirical
measure-valued processes, and identification of the limiting dynamics. Such an analysis is deferred to a separate work. Nevertheless, the exact decomposition established above provides a natural basis for constructing a computationally cheaper gradient estimator by retaining only the leading-order contribution.
 
\section{Minimal-VI SGD algorithm}
\label{min-VISGD-sec}

\subsection{Construction of the gradient estimator}

Based on \eqref{eq:MF-gradient-decomposition}, we construct a Minimal-VI gradient approximation by neglecting the covariance correction of order
$N^{-2}$ and independently estimating the two Gaussian expectations in the leading-order term. Let $Z^1=(Z_K^1,Z_W^1)$ and $Z^2=(Z_K^2,Z_W^2)$
be two independent realizations of $\gamma=\gamma^K\otimes\gamma^W$, shared across all particles to evaluate the prediction residual
and the derivatives, respectively. More precisely, we approximate the expected network prediction by
\begin{align*}
&\langle\phi_{u,v}(\cdot,\cdot,x),
\nu^N\otimes\gamma\rangle\approx
\frac{1}{N}\sum_{i=1}^N
\phi_{u,v}(\theta^i,Z^1,x),
\end{align*}
and the expected derivative of the contribution
of particle $r$ by
\begin{align*}
&\langle\nabla_{\theta^r}
\phi_{u,v}(\theta^r,\cdot,x),\gamma\rangle\approx
\nabla_{\theta^r}\phi_{u,v}(\theta^r,Z^2,x).
\end{align*}
The resulting gradient estimator is
\begin{equation}
\begin{split}
&G_{\mathrm{MF}}^{r,N}(\theta,x,y)=\frac{1}{N\sigma_\varepsilon^2}
\sum_{u,v}
\left(
\frac{1}{N}\sum_{i=1}^N
\phi_{u,v}(\theta^i,Z^1,x)-y_{u,v}
\right)\\
&\qquad\qquad\qquad\times
\nabla_{\theta^r}\phi_{u,v}(\theta^r,Z^2,x).
\end{split}
\label{eq:MF-gradient}
\end{equation}
The four components of this estimator are obtained by substituting
\eqref{eq:grad-phi-mK}--\eqref{eq:grad-phi-rhoW} into \eqref{eq:MF-gradient}. Unlike the standard Monte Carlo estimator in \eqref{eq:MC-gradient}, which uses independent Gaussian realizations across particles, the Minimal-VI estimator uses the same Gaussian pair $Z^1$ for evaluating the contribution of every particle to the network prediction and the same
Gaussian pair $Z^2$ for evaluating their derivatives. The independence between $Z^1$ and $Z^2$ is essential for independently estimating the two expectations appearing in the leading-order term of \eqref{eq:MF-gradient-decomposition}.

\subsection{Bias and stochastic gradient dynamics}

For fixed $\theta$, $x$, and $y$, taking the
expectation in \eqref{eq:MF-gradient} with respect
to the independent Gaussian pairs $Z^1$ and $Z^2$
yields
\begin{align*}
&\mathbb E[
G_{\mathrm{MF}}^{r,N}(\theta,x,y)]\\
&=\frac{1}{N\sigma_\varepsilon^2}
\sum_{u,v}
\mathbb E
\bigg[
\left(
\frac{1}{N}\sum_{i=1}^N
\phi_{u,v}(\theta^i,Z^1,x)-y_{u,v}
\right)\\
&\hspace{2.5cm}\times
\nabla_{\theta^r}
\phi_{u,v}(\theta^r,Z^2,x)
\bigg].
\end{align*}
By independence of $Z^1$ and $Z^2$, we obtain
\begin{align*}
&\mathbb E[
G_{\mathrm{MF}}^{r,N}(\theta,x,y)]\\
&=\frac{1}{N\sigma_\varepsilon^2}
\sum_{u,v}
\left(
\frac{1}{N}\sum_{i=1}^N
\mathbb E_{Z^1}
[\phi_{u,v}(\theta^i,Z^1,x)]
-y_{u,v}
\right)\\
&\qquad\times
\mathbb E_{Z^2}
[\nabla_{\theta^r}
\phi_{u,v}(\theta^r,Z^2,x)]\\
&=\frac{1}{N\sigma_\varepsilon^2}
\sum_{u,v}
\Big(
\langle\phi_{u,v}(\cdot,\cdot,x),
\nu^N\otimes\gamma\rangle-y_{u,v}
\Big)\\
&\qquad\times
\langle\nabla_{\theta^r}
\phi_{u,v}(\theta^r,\cdot,x),\gamma\rangle.
\end{align*}
Thus, although the same Gaussian realization is shared across particles, the Minimal-VI
estimator remains unbiased for the leading-order term in \eqref{eq:MF-gradient-decomposition}. Indeed, independence across particles is not required when estimating the expectation of their average. Consequently, by \eqref{eq:MF-gradient-decomposition}, we have
\begin{equation}
\begin{split}
&\mathbb E[G_{\mathrm{MF}}^{r,N}(\theta,x,y)]\\
&\quad=
\nabla_{\theta^r}\mathbb E_{q_\theta^N}
[\mathcal L(f^N(\mathbf K,\mathbf W,x),y)]
-\frac{1}{N^2}R^r(\theta^r,x).
\end{split}
\label{eq:MF-gradient-bias}
\end{equation}

Combining \eqref{eq:MC-unbiasedness} and
\eqref{eq:MF-gradient-bias}, we obtain
\begin{equation}
\begin{split}
&\mathbb E[
G_{\mathrm{MC}}^{r,N}(\theta,x,y)]
-
\mathbb E[
G_{\mathrm{MF}}^{r,N}(\theta,x,y)]=
\frac{1}{N^2}R^r(\theta^r,x).
\end{split}
\label{eq:MC-MF-gradient-difference}
\end{equation}
Under the moment bounds discussed in Section~\ref{MF-sec}, the difference between the expectations of the two gradient estimators is therefore of order $N^{-2}$. Replacing the exact expected-loss gradient in \eqref{sgd-particle} by \eqref{eq:MF-gradient} yields the Minimal-VI SGD dynamics, for $1\leq r\leq N$ and $j\geq 0$,
\begin{equation}
\begin{split}
\theta_{j+1}^r
&=\theta_j^r-
\eta G_{\mathrm{MF}}^{r,N}(\theta_j,x^j,y^j)-
\frac{\eta}{N}
\nabla_{\theta_j^r}
\mathrm{KL}(q_{\theta_j^r}\|P_0^1).
\end{split}
\label{eq:MF-SGD}
\end{equation}
At each iteration, two fresh independent Gaussian pairs are generated, independently of the current variational parameters and training observation, and shared across all particles. The MC and Minimal-VI training schemes thus have the same leading-order conditional drift under the natural time rescaling introduced in \eqref{emp-meas}. This observation motivates the conjecture that the two schemes share a common mean-field limit. However, sharing Gaussian realizations across particles introduces a different dependence structure in the stochastic gradient estimators. Consequently, even if the two schemes share a common mean-field limit, their finite-width fluctuation behaviors may differ. Establishing their convergence and characterizing the associated fluctuations require further theoretical analysis.

\subsection{Computational complexity}

The main computational advantage of Minimal-VI arises from the reduction in the number of Gaussian realizations and the number of evaluations of the network prediction and its derivatives. As discussed in Section~\ref{MC-appr-sect}, each iteration of standard MC training requires $BN$ independent Gaussian pairs, corresponding to $BN(md'^2+1)$ independent scalar Gaussian variates. In contrast, Minimal-VI requires only two independent Gaussian pairs, corresponding to $2(md'^2+1)$ independent scalar Gaussian variates, regardless of the number of particles $N$. To compare the computational costs of the two gradient estimators, recall that each convolutional kernel has spatial dimensions $d'\times d'$ and $m$ input channels, while the output feature map has dimensions $d_1\times d_2$. Using a direct implementation of the cross-correlation operation, the computational cost of evaluating the feature map associated with one kernel is $\mathcal O(d_1d_2md'^2)$. For the MC estimator, the network prediction must be evaluated for each of the $B$ independent realizations of the $N$ convolutional kernels
and their associated output weights. By reusing the network prediction and intermediate quantities when computing the gradients with respect to the different particles, the overall computational cost of evaluating the expected-loss gradient estimator is $\mathcal O(BNd_1d_2md'^2)$. For Minimal-VI, the two Gaussian realizations are used separately to evaluate the network prediction and its derivatives. The corresponding computational cost is therefore $\mathcal O(Nd_1d_2md'^2)$. The computational cost of evaluating the KL gradient is $\mathcal O(Nmd'^2)$ for both schemes. Hence, although the number of Gaussian variates required by Minimal-VI is independent of the network width, its computational cost still increases linearly with the number of particles
under the direct implementation considered here. The main computational improvement is the elimination of the factor $B$ in the evaluation of the expected-loss gradient estimator. Table~\ref{tab:computational-complexity} summarizes the sampling requirements and computational costs of the two training schemes.

\begin{table}[t]
\centering
\caption{Comparison of the sampling requirements and computational costs per SGD iteration.}
\label{tab:computational-complexity}
\renewcommand{\arraystretch}{1.3}
\begin{tabular}{lcc}
\hline
 & MC & Minimal-VI\\
\hline
Gaussian pairs
& $BN$ & $2$\\
Scalar Gaussian variates
& $BN(md'^2+1)$
& $2(md'^2+1)$\\
Expected-loss gradient
& $\mathcal O(BNd_1d_2md'^2)$
& $\mathcal O(Nd_1d_2md'^2)$\\
KL gradient
& $\mathcal O(Nmd'^2)$
& $\mathcal O(Nmd'^2)$\\
\hline
\end{tabular}
\end{table}

The actual computational savings depend on the implementation, hardware, and architectural parameters. In the following section, we numerically investigate these savings, together with the predictive performance and empirical mean-field behavior of the two training schemes.

\section{Numerical experiments}

Using the NYU Depth v2 dataset
\cite{silberman2012indoor}, which contains RGB images paired with ground-truth depth maps of indoor scenes, we compare the computational efficiency and predictive performance of MC and Minimal-VI (MF) and investigate their conjectured common mean-field limit. Since the considered architecture consists of a single convolutional hidden layer, our objective
is not to compete with state-of-the-art depth estimation models, but rather to provide a controlled experimental framework for investigating the computational benefits of mean-field variational training. Particular attention is paid to the trade-off between computational efficiency and predictive accuracy, as well as to the influence of network width, training-set size, and convolutional kernel dimensions on predictive performance.

\subsection{Experimental setup}
\label{subsec:experimental-setup}

Throughout the numerical experiments, we use the softplus activation function $\sigma(z)=\log(1+e^z)$. For the initial comparison between MC and MF, we consider $N=10$ hidden units, kernel sizes $d'\in\{3,5\}$, and learning rates $\eta\in\{10^{-5},5\times10^{-5},10^{-4}\}$. Both algorithms are trained for $50$ epochs on $n=100$ images, with $B_{\mathrm{MC}}=30$ samples per MC gradient estimate. Additional MF experiments are conducted with $1\times1$ kernels to investigate
the influence of the spatial receptive field on predictive performance. The prior distributions are centered isotropic Gaussians with unit variance, namely, $m_{0,K}=0,\quad \sigma_{0,K}=1,\qquad
m_{0,W}=0$, and $\sigma_{0,W}=1$. The components of the variational means are initialized independently from $\mathcal N(0,0.1^2)$, while $\rho_K^i=\rho_W^i=-2$ for all $i=1,\ldots,N$, corresponding to an initial variational standard deviation of $g(-2)=\log(1+e^{-2})\approx 0.1269$. Training is performed using simultaneous (Jacobi-style) parameter updates according to \eqref{eq:MC-SGD} and \eqref{eq:MF-SGD}. More precisely, the gradients with respect to all particle parameters are computed from the same parameter configuration before any update is applied. Both algorithms use the same regularized variational objective, differing only in the approximation of the expected-loss gradient. Depth maps are normalized by the global maximum depth $y_{\max}=9.9955$ m, so that the normalized depth values lie in $[0,1]$. During training, we monitor the evolution of the reconstruction error and record the total training time for each configuration. After training, predictive performance is evaluated on a held-out test set of $654$ images using the learned variational distributions. For interpretability, the root mean squared error (RMSE) is reported in the original depth scale:
\begin{equation}
\mathrm{RMSE}
=
y_{\max}\sqrt{\mathrm{MSE}_{\mathrm{norm}}},
\label{eq:test-rmse}
\end{equation}
where $\mathrm{MSE}_{\mathrm{norm}}$ denotes the mean squared error computed in the normalized depth scale. The resulting RMSE values are expressed in meters. The experimental configurations used to investigate the influence of network width and training-set size, as well as the empirical mean-field behavior of the two algorithms, are specified separately in the corresponding subsections.

\subsection{Computational efficiency and predictive performance}
\label{subsec:computational-performance}

\subsubsection{Training behavior}

\begin{figure*}[t]
    \centering
    \includegraphics[width=0.48\textwidth]
    {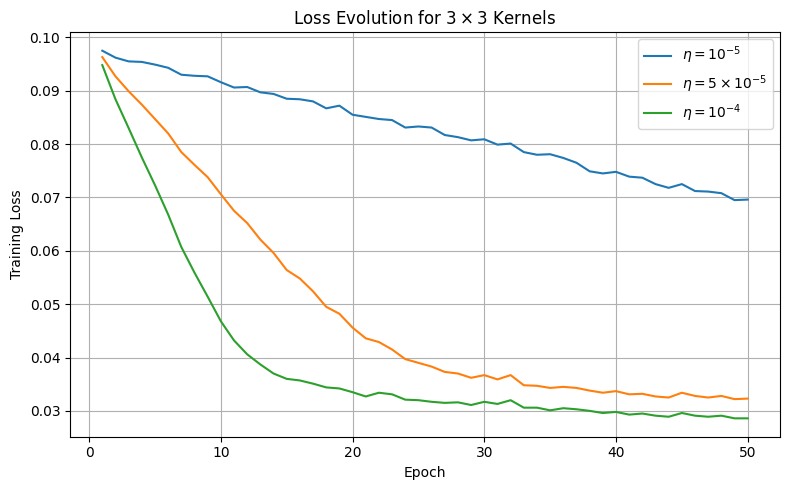}
    \hfill
    \includegraphics[width=0.48\textwidth]
    {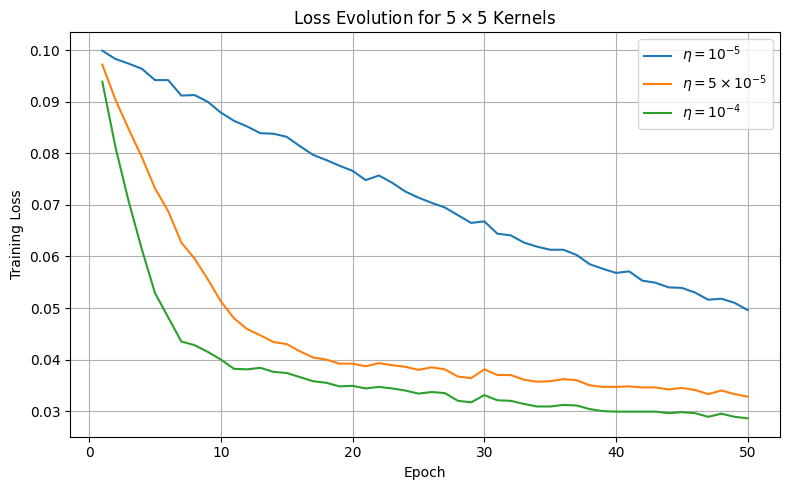}

    \medskip

    \includegraphics[width=0.48\textwidth]
    {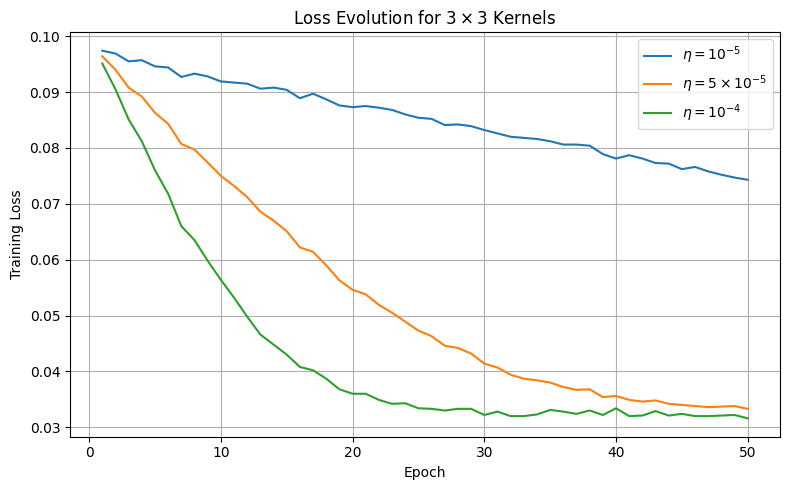}
    \hfill
    \includegraphics[width=0.48\textwidth]
    {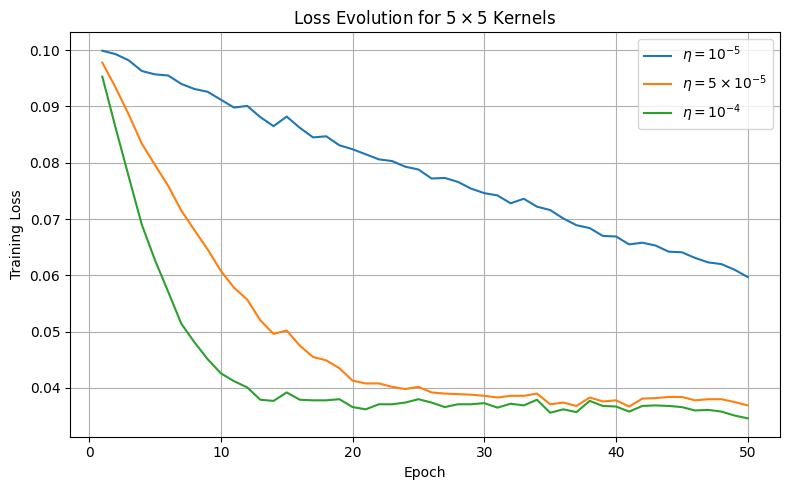}
    \caption{Evolution of the training loss for MC (top row) and MF (bottom row) with
    $3\times3$ kernels (left column) and $5\times5$ kernels (right column), for
    different learning rates. All configurations use $N=10$ hidden units and $n=100$ training images over $50$ epochs.}
    \label{fig:training-loss-comparison}
\end{figure*}

Figure~\ref{fig:training-loss-comparison} illustrates the evolution of the training loss for the MC and MF algorithms with $3\times3$ and $5\times5$ kernels and different learning rates. For both algorithms and kernel sizes, increasing the learning rate substantially improves the optimization performance within the considered training horizon. In particular, the learning rate $\eta=10^{-4}$ consistently yields the lowest
final training losses, whereas $\eta=10^{-5}$ results in a considerably slower decrease of
the training loss.

Table~\ref{tab:training-loss-comparison} reports the final training losses obtained after $50$ epochs. For MC, both kernel sizes attain a final training loss of approximately $0.0286$ at $\eta=10^{-4}$. The corresponding losses for MF are $0.0316$ and $0.0346$ for the $3\times3$ and $5\times5$ configurations, respectively. Although MC consistently achieves lower final training losses for the matched configurations, the differences between the two algorithms remain relatively moderate. Moreover, increasing the
kernel size does not systematically improve the final training loss. These observations suggest that, within the considered architecture and range of hyperparameters, the learning rate has a stronger influence on the training behavior than the spatial dimensions of the convolutional kernels.

\begin{table}[t]
\centering
\caption{Final training losses of MC and MF after $50$ epochs with $N=10$ and $n=100$.}
\label{tab:training-loss-comparison}
\renewcommand{\arraystretch}{1.1}
\begin{tabular}{cccc}
\hline
$d'$ & $\eta$ & MC & MF \\
\hline
3 & $10^{-5}$        & 0.0696 & 0.0743 \\
3 & $5\times10^{-5}$ & 0.0323 & 0.0333 \\
3 & $10^{-4}$        & 0.0286 & 0.0316 \\
\hline
5 & $10^{-5}$        & 0.0496 & 0.0597 \\
5 & $5\times10^{-5}$ & 0.0328 & 0.0369 \\
5 & $10^{-4}$        & 0.0286 & 0.0346 \\
\hline
\end{tabular}
\end{table}

\subsubsection{Computational efficiency and test performance}

Table~\ref{tab:full_comparison} compares the predictive performance and training times of
the MC and MF algorithms. Consistently with the training behavior, increasing the learning
rate improves test accuracy for both kernel sizes, with the best performance achieved at
$\eta=10^{-4}$. Across the six configurations, MF achieves training speedups ranging from $12.9$ to $18.7$, at the cost of a relative increase in test RMSE of approximately $2.7$--$11.3\%$. In particular, for $3\times3$ kernels and $\eta=10^{-4}$, MF achieves a test RMSE of $1.693$ m compared with $1.584$ m for MC, while reducing the training time from $691.4$ to $53.7$ minutes. Similarly, for $5\times5$ kernels and the same learning rate, MF achieves a test RMSE of $1.772$ m compared with $1.592$ m for MC, while reducing the training time from $1421.0$ to $76.0$ minutes.

\begin{table}[t]
\centering
\caption{Predictive performance and training time of MC ($B_{\mathrm{MC}}=30$) and MF over $50$ epochs with $N=10$ and $n=100$. Speedup is defined as the ratio of MC to MF training times.}
\label{tab:full_comparison}
\setlength{\tabcolsep}{3pt}
\small
\begin{tabular}{ccrrrrr}
\hline
& & \multicolumn{2}{c}{RMSE (m)}
& \multicolumn{2}{c}{Time (min)} & \\
\cline{3-4}\cline{5-6}
$d'$ & $\eta$ & MC & MF & MC & MF & Speedup \\
\hline
3 & $10^{-5}$        & 2.713 & 2.804 & 701.0
& 53.8 & 13.0 \\
3 & $5\times10^{-5}$ & 1.736 & 1.783 & 750.7
& 53.5 & 14.0 \\
3 & $10^{-4}$        & 1.584 & 1.693 & 691.4
& 53.7 & 12.9 \\
\hline
5 & $10^{-5}$        & 2.317 & 2.538 & 1223.7
& 74.7 & 16.4 \\
5 & $5\times10^{-5}$ & 1.773 & 1.876 & 1001.4
& 75.5 & 13.3 \\
5 & $10^{-4}$        & 1.592 & 1.772 & 1421.0
& 76.0 & 18.7 \\
\hline
\end{tabular}
\end{table}

For both algorithms, increasing the kernel size from $3\times3$ to $5\times5$ results in a
substantial increase in training time, consistently with the computational complexity discussed in Section~\ref{min-VISGD-sec}. In contrast, the learning rate has a less systematic influence on the computational cost. Interestingly, at $\eta=10^{-4}$, the larger kernels do not provide an improvement in test accuracy for either algorithm, despite their higher computational cost and larger number of variational parameters. Taken together, these results illustrate the computational advantage of Minimal-VI relative to MC, while maintaining comparable predictive accuracy in the considered experimental setting.

\subsubsection{Qualitative depth estimation}

\begin{figure}[t]
    \centering
    \includegraphics[width=\linewidth]
    {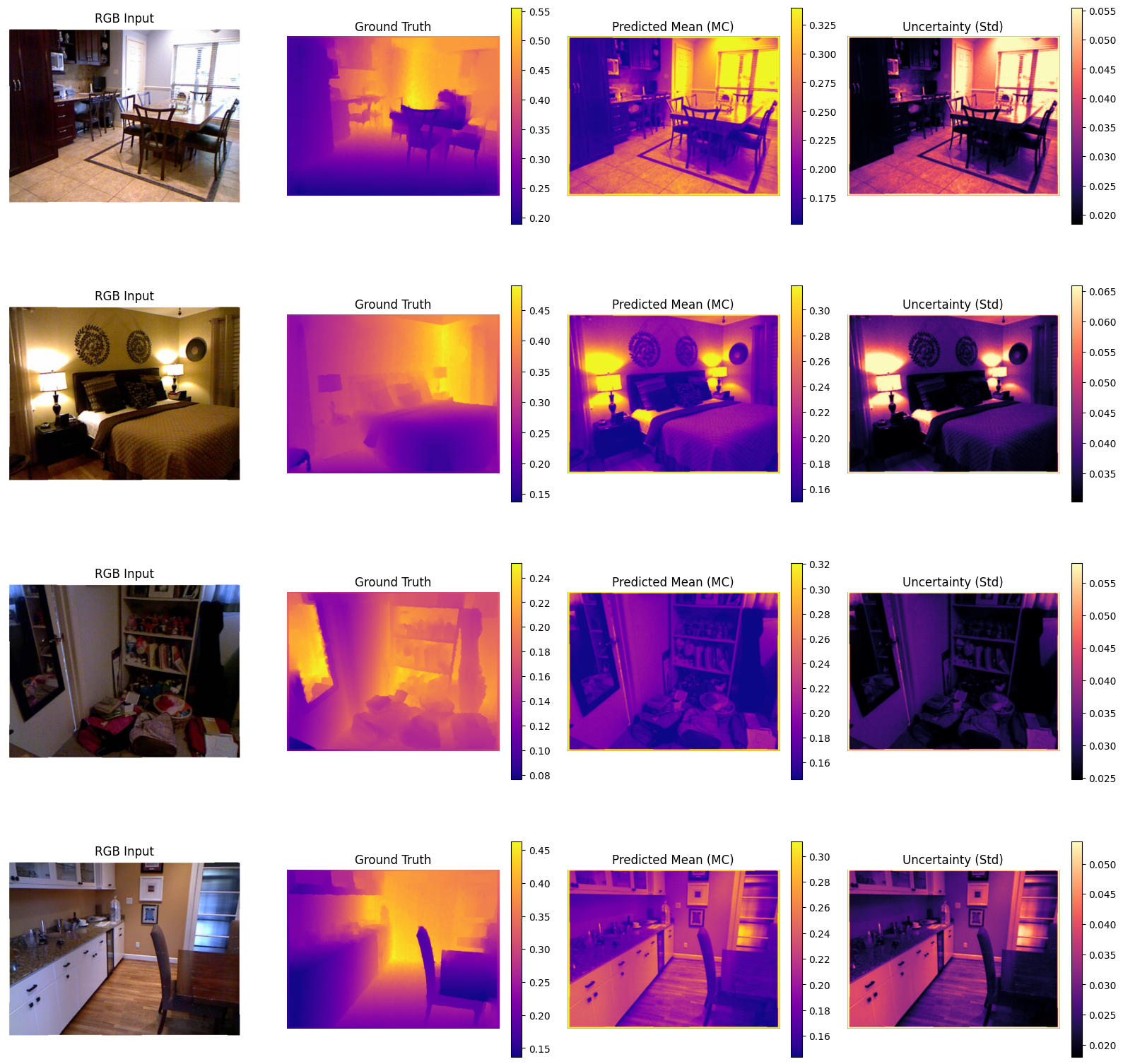}
    \caption{Qualitative depth estimation results of the Bayesian MC CNN with $3\times3$ kernels and $\eta=10^{-4}$ on the NYU Depth v2 dataset. From left to right: RGB input, ground-truth depth, posterior mean prediction, and pixel-wise posterior standard deviation.}
    \label{qual-fig}
\end{figure}

Figure~\ref{qual-fig} presents qualitative depth estimation results obtained with the MC model using $3\times3$ kernels and $\eta=10^{-4}$, corresponding to its best-performing configuration in Table~\ref{tab:full_comparison}. Each row corresponds to a different test image. From left to right, the columns display the RGB input, the ground-truth depth map, the Monte Carlo estimate of the posterior mean prediction, and the pixel-wise standard deviation of the network predictions across posterior samples.

These qualitative results complement the quantitative comparison by illustrating the
depth predictions produced by the shallow Bayesian CNN. In addition to point predictions,
the variational posterior provides information about the variability of the network output
induced by uncertainty in its parameters. In particular, the pixel-wise standard deviation
across posterior samples provides an estimate of the epistemic component of predictive
uncertainty. This quantity should be distinguished from the total predictive uncertainty, which also includes the observation noise specified by the likelihood model.

\subsubsection{Effect of model and dataset size}

To further investigate the predictive performance of Minimal-VI beyond the initial experimental configuration, we consider different combinations of training-set size, network width, and convolutional kernel dimensions. 

First, we investigate the performance of MF with $1\times1$ kernels while keeping $N=10$ and $n=100$. At $\eta=10^{-4}$, this configuration achieves a test RMSE of $1.5010$ m in $32.9$ minutes, outperforming the larger kernels in the initial experimental setting. This result is particularly interesting because a $1\times1$ convolution does not directly exploit neighboring spatial information. Its performance suggests that increasing the spatial receptive field alone does not necessarily improve predictive accuracy in the considered single-layer architecture.

We next increase the training-set size to $n=795$ and the network width to $N=30$, while keeping the learning rate fixed at $\eta=10^{-4}$. We subsequently increase the network width to $N=100$ while keeping the
training-set size fixed. The corresponding test RMSE values for both
$1\times1$ and $3\times3$ kernels are reported in Table~\ref{tab:mf_scaling}.

\begin{table}[t]
\centering
\caption{Effect of training-set size, network width, and kernel size on the test performance of the MF algorithm with $\eta=10^{-4}$.}
\label{tab:mf_scaling}
\renewcommand{\arraystretch}{1.2}
\begin{tabular}{cccc}
\hline
& & \multicolumn{2}{c}{Test RMSE (m)} \\
\cline{3-4}
$n$ & $N$ & $1\times1$ & $3\times3$ \\
\hline
100 & 10  & 1.5010 & 1.6925 \\
795 & 30  & 1.3537 & 1.3629 \\
795 & 100 & 1.3356 & 1.3336 \\
\hline
\end{tabular}
\end{table}
For $3\times3$ kernels, jointly increasing the training-set size from $100$ to $795$ and the network width from $10$ to $30$ reduces the test RMSE from $1.6925$ to $1.3629$ m, corresponding to a reduction of approximately $19.5\%$. For $1\times1$ kernels, the corresponding reduction is approximately $9.8\%$. Since both the training-set size and the network width are modified simultaneously, these improvements cannot be attributed exclusively to either factor. Further increasing the network width from $N=30$ to $N=100$, while keeping $n=795$ fixed, yields additional improvements for both kernel sizes. In particular, the test RMSE decreases from $1.3629$ to $1.3336$ m for $3\times3$ kernels and from $1.3537$ to $1.3356$ m for $1\times1$ kernels.
\begin{figure}[t]
    \centering
    \includegraphics[width=\linewidth]
    {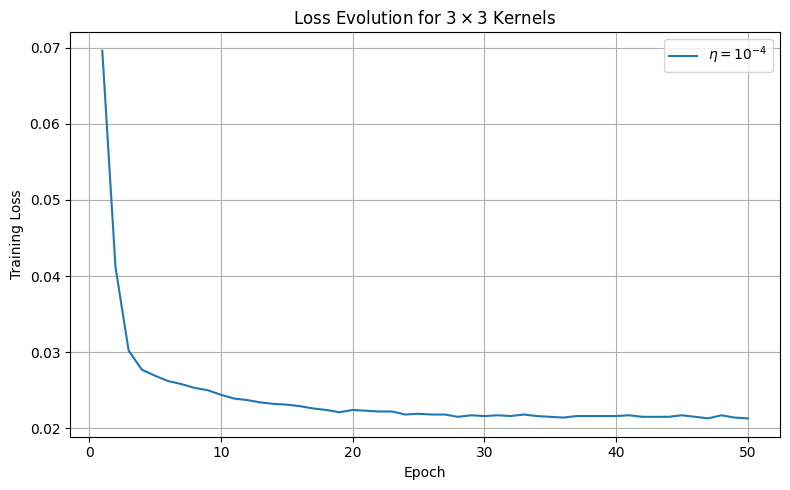}
    \medskip
    \includegraphics[width=\linewidth]
    {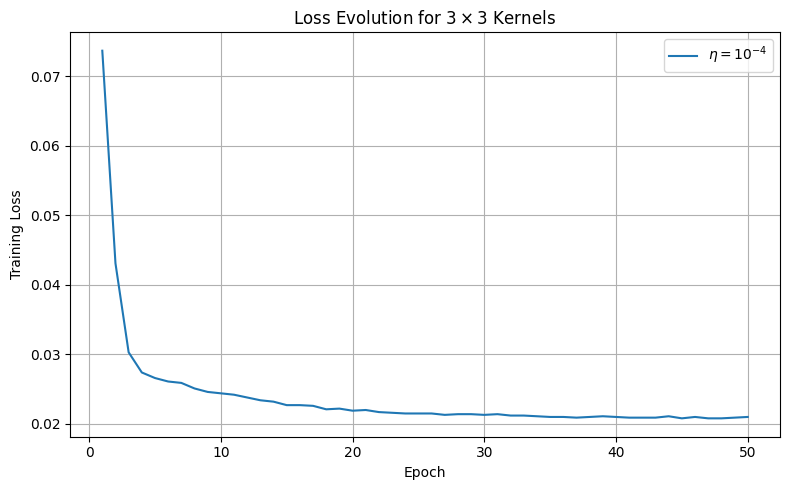}
    \caption{Evolution of the MF training loss with $3\times3$ kernels, $n=795$ training images, and $\eta=10^{-4}$, for $N=30$ (top) and $N=100$ (bottom).}
    \label{fig:mf-scaling-training}
\end{figure}
Figure~\ref{fig:mf-scaling-training} illustrates the evolution of the training loss for the $3\times3$ configurations with $N=30$ and $N=100$. For $N=30$, the training loss decreases rapidly during the initial epochs and subsequently stabilizes around epoch $20$. Another interesting observation is that the difference in predictive performance between the $1\times1$ and $3\times3$ configurations becomes considerably smaller as the training-set size and network width increase. For $n=795$ and $N=100$, both configurations achieve essentially the same test RMSE. These results illustrate the potential of Minimal-VI beyond the initial small-scale configuration and motivate a more systematic investigation of the influence of training-set size and convolutional kernel dimensions on predictive performance.

\subsection{Empirical distributions of the variational parameters}
\label{subsec:empirical-distributions}

We next investigate the distributional behavior of the variational parameters under the MC and MF dynamics. As a first step, we compare their empirical distributions at different stages of training for a fixed network width. To reduce the dimension of the parameter space and the computational cost of the simulations, we consider $1\times1$ convolutional kernels. We fix the network width at $N=300$ and the rescaled time horizon at $T=1$. Both algorithms process the same sequence of $300$ training observations, each used once. The prior distributions are centered isotropic Gaussians with standard deviation $0.2$. Following \cite{Descours2023LawOL}, the initial variational parameters are sampled around the prior parameters:
\begin{align*}
m_{K,0}^i &\sim \mathcal N(0,0.01 I_{md'^2}),\\
m_{W,0}^i &\sim \mathcal N(0,0.01),\\
\rho_{K,0}^i,\rho_{W,0}^i
&\sim \mathcal N(g^{-1}(0.2),0.01).
\end{align*}
Recall that the empirical measure $\mu_t^N$ introduced in \eqref{emp-meas} describes the distribution of the variational parameters across the $N$ particles at rescaled time $t$. To visualize the evolution of this measure, we consider the four scalar observables $\|m_K\|_F$, $m_W$, $\rho_K$, and $\rho_W$. The corresponding histograms represent one-dimensional projections of the empirical measure. We compare these empirical distributions at rescaled times $t\in\{0,0.5,1\}$, corresponding
to SGD iterations $0$, $150$, and $300$, respectively.

\begin{figure*}[t]
\centering
\setlength{\tabcolsep}{1pt}

\begin{tabular}{@{}c@{\hspace{3pt}}cccc@{}}
& $\|m_K\|_F$ & $m_W$ & $\rho_K$ & $\rho_W$ \\

$t=0$ &
\includegraphics[width=0.22\textwidth]{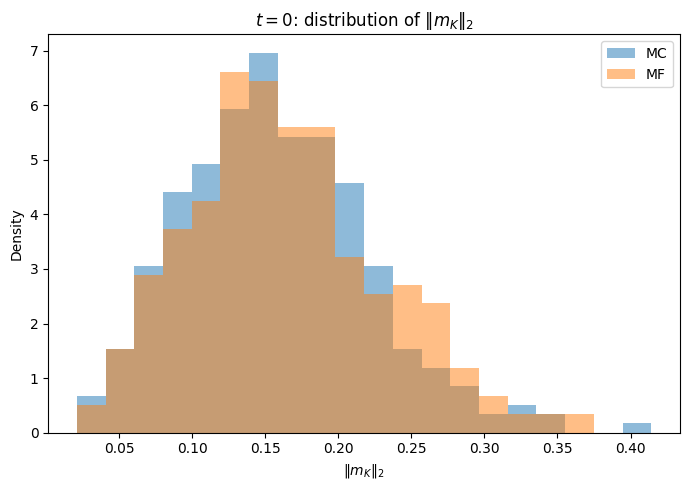} &
\includegraphics[width=0.22\textwidth]{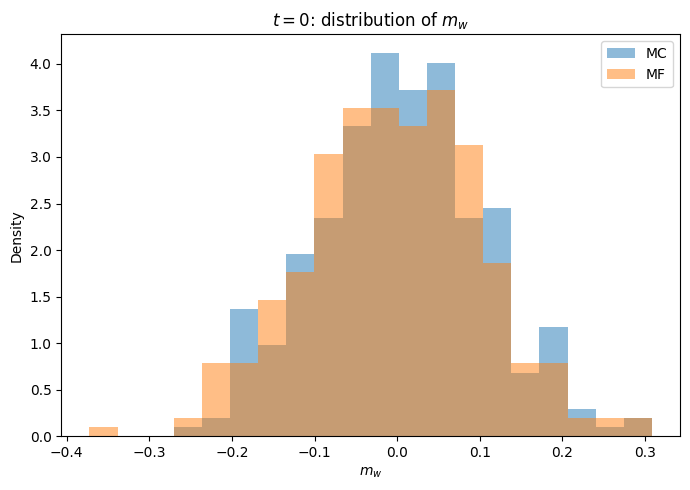} &
\includegraphics[width=0.22\textwidth]{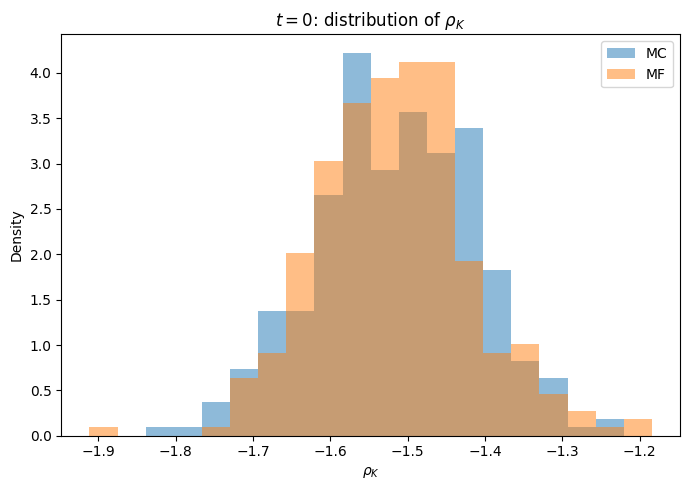} &
\includegraphics[width=0.22\textwidth]{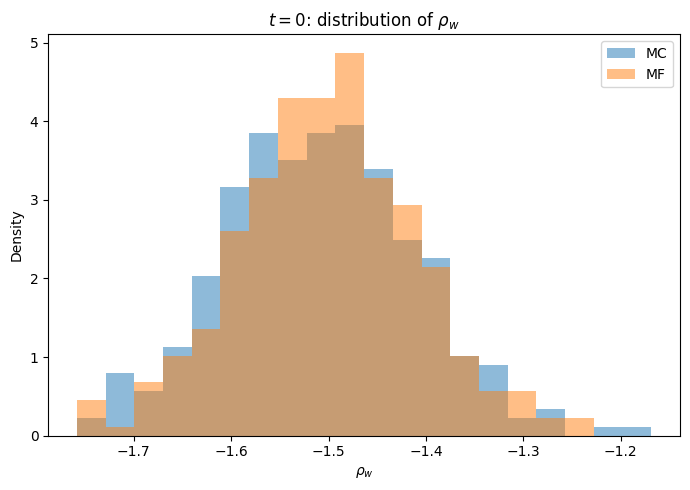} \\

$t=0.5$ &
\includegraphics[width=0.22\textwidth]{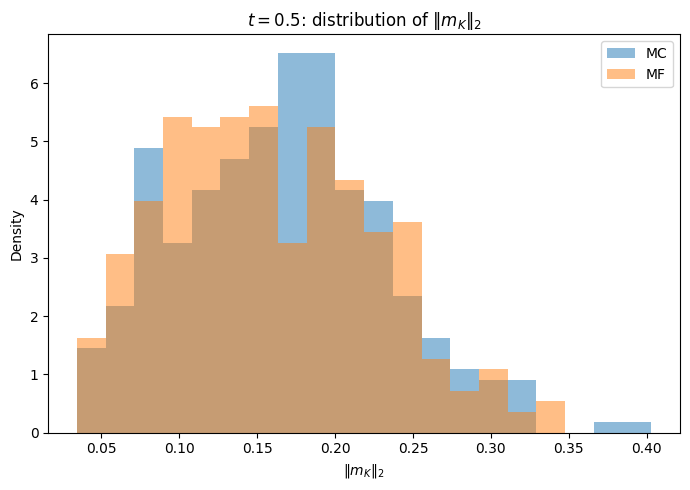} &
\includegraphics[width=0.22\textwidth]{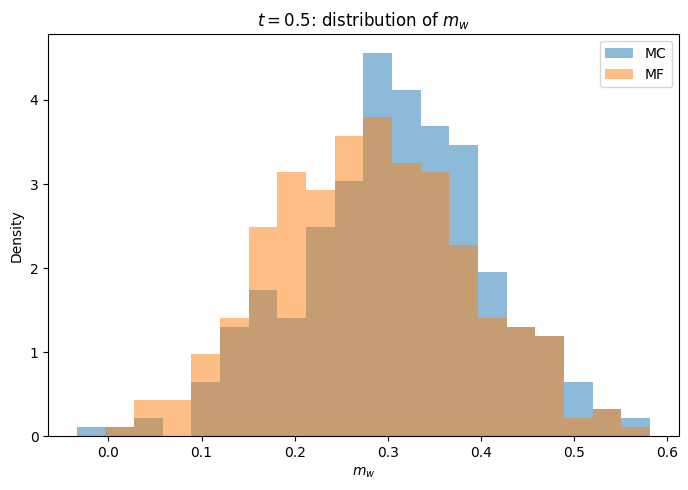} &
\includegraphics[width=0.22\textwidth]{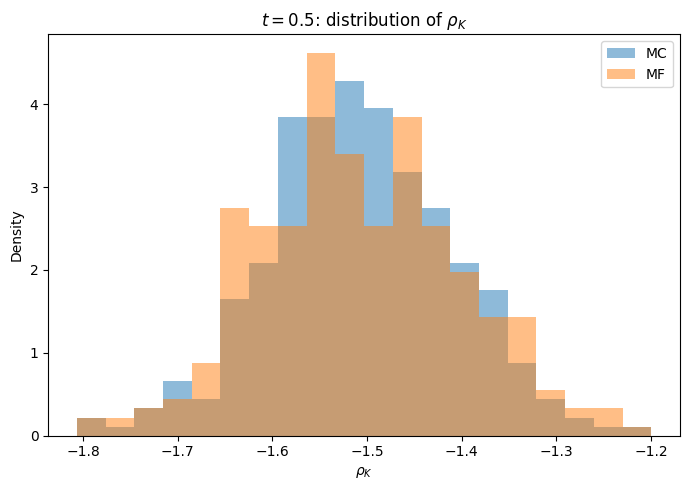} &
\includegraphics[width=0.22\textwidth]{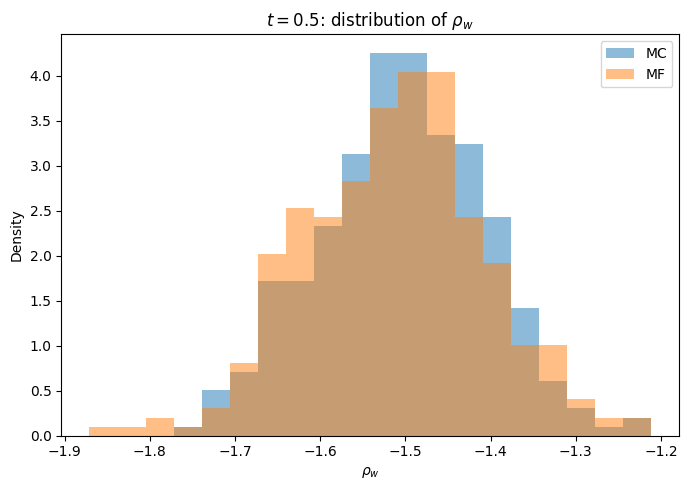} \\

$t=1$ &
\includegraphics[width=0.22\textwidth]{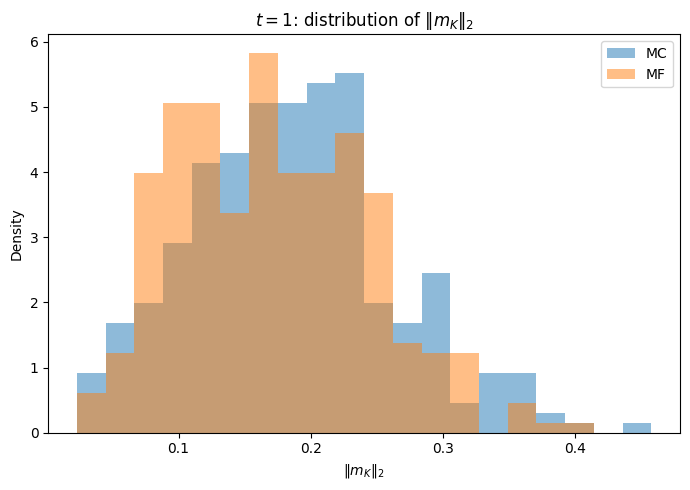} &
\includegraphics[width=0.22\textwidth]{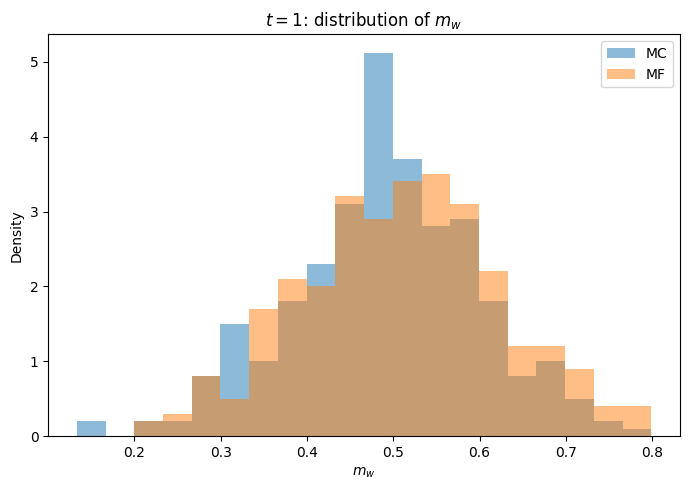} &
\includegraphics[width=0.22\textwidth]{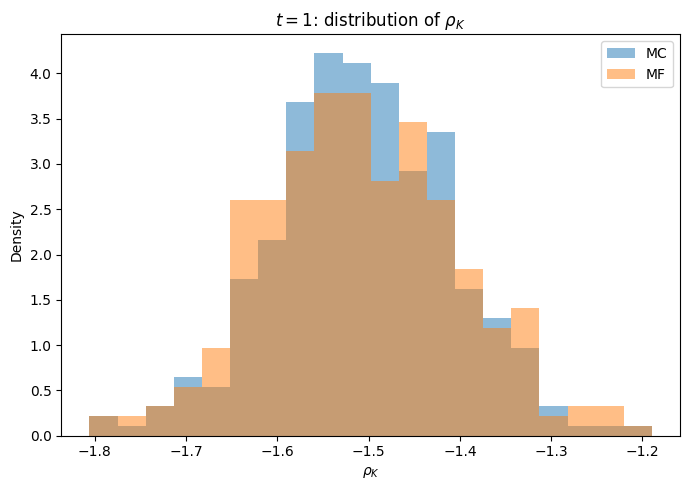} &
\includegraphics[width=0.22\textwidth]{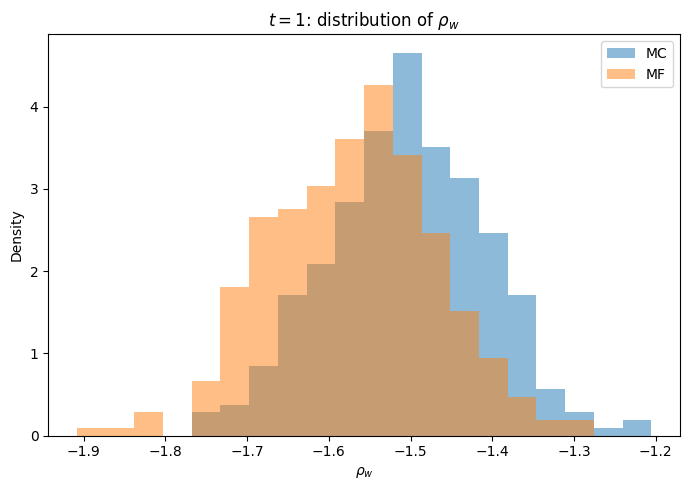}
\end{tabular}

\caption{Empirical distributions of the variational parameters under the MC and MF dynamics at rescaled times $t=0$, $0.5$, and $1$, for $N=300$ and $1\times1$ convolutional kernels.}
\label{fig:parameter-histograms}
\end{figure*}

Figure~\ref{fig:parameter-histograms} shows substantial overlap between the MC and MF empirical distributions at $t=0.5$. This agreement is largely preserved at $t=1$ for $\|m_K\|_F$, $m_W$, and $\rho_K$, although a moderate shift is observed for $\rho_W$. These observations provide qualitative evidence of similar distributional behavior under the two training schemes. Nevertheless, agreement between a finite collection of one-dimensional projections does not imply agreement between the corresponding joint empirical distributions. Moreover, this comparison is performed at a single network width and therefore does not establish convergence toward a common mean-field limit. This motivates the more systematic numerical investigation presented in the following subsection, where we examine the behavior of empirical observables as the network width increases.

\subsection{Empirical investigation of the mean-field limit}
\label{subsec:empirical-measures}

We investigate numerically whether MC and Minimal-VI (MF) training approach a common mean-field limit. For $A\in\{\mathrm{MC},\mathrm{MF}\}$, define $\nu_j^{N,A}=\frac1N\sum_{i=1}^N
\delta_{\theta_j^{i,A}}$ and $\mu_t^{N,A}=\nu_{\lfloor Nt\rfloor}^{N,A}$. We consider four terminal-time observables associated with $\theta=(m_K,\rho_K,m_W,\rho_W)$: $f_K(\theta)=\|m_K\|_F$, $f_W(\theta)=|m_W|$, $f_{\rho_K}(\theta)=\rho_K$, and $f_{\rho_W}(\theta)=\rho_W$.

\paragraph{Experimental setup}
We use 795 training images from the NYU Depth v2 dataset. To reduce computational cost, the images and the depth maps are spatially downsampled to $60\times80$ pixels. We use $3\times3$ convolutional kernels, a learning rate $\eta=10^{-3}$, and a rescaled terminal time $T=10$. For each $N\in\{10,20,\ldots,260\}$, we perform $R=50$ independent paired repetitions, each consisting of $\lfloor NT\rfloor$ SGD iterations, with one training-data pair sampled with replacement at each iteration. Within each repetition, MC and MF share the initial parameters and training-data sequence but use separate Gaussian random streams. MC uses $B_{\mathrm{MC}}=10$ samples per update. The prior distributions are centered Gaussians with standard deviation $0.2$. The components of the variational means are initialized independently from $\mathcal N(0,0.2^2)$, while the initial variational standard deviations are set to $0.2$. For a test function $f$ and repetition $s$, define $X_{N,s}^{MC}(f)=\langle\mu_T^{N,MC,(s)},f\rangle,X_{N,s}^{MF}(f)=\langle\mu_T^{N,MF,(s)},f\rangle, \overline X_N^{MC}(f)=\frac1R\sum_{s=1}^R X_{N,s}^{MC}(f)$, and $\overline X_N^{MF}(f)=\frac1R\sum_{s=1}^R X_{N,s}^{MF}(f)$. Agreement between the algorithms is quantified by the mean absolute paired discrepancy
\begin{equation}
D_N(f)=\frac1R\sum_{s=1}^R
\big|X_{N,s}^{MC}(f)-X_{N,s}^{MF}(f)\big|.
\label{eq:paired-discrepancy}
\end{equation}
Approximate pointwise $95\%$ confidence intervals for the expected discrepancies and empirical observable means are constructed using Student's $t$-distribution with $R-1$ degrees of freedom.

\begin{figure}[t]
\centering
\includegraphics[width=\linewidth]
{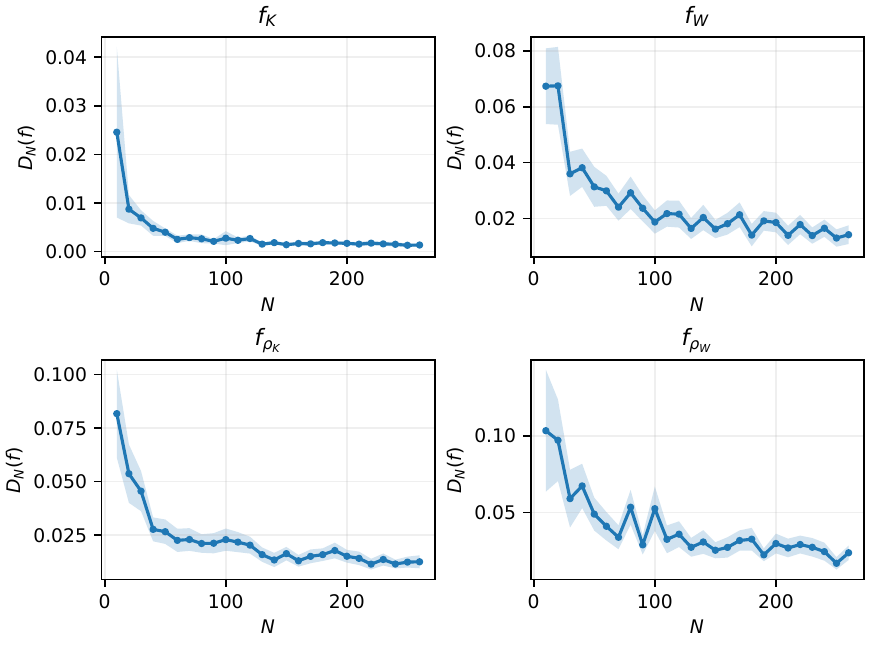}
\caption{Mean absolute paired discrepancies $D_N(f)$
at $T=10$. Shaded bands represent approximate
pointwise $95\%$ confidence intervals based on
$R=50$ paired repetitions.}
\label{fig:empirical-discrepancies}
\end{figure}

\paragraph{Agreement of the two algorithms} Figure~\ref{fig:empirical-discrepancies} shows an overall decrease in the paired discrepancies for all four observables. Between $N=10$ and $N=260$, the discrepancies decrease from $0.02458$ to $0.00137$ for $f_K$, from $0.06733$ to $0.01426$ for $f_W$, from $0.08175$ to $0.01251$ for $f_{\rho_K}$, and from $0.10339$ to $0.02361$ for $f_{\rho_W}$. These correspond to reductions of approximately $94.4\%$, $78.8\%$, $84.7\%$, and $77.2\%$, respectively. Despite local variations, the confidence intervals at the two endpoints are well separated for all four observables, supporting increasing agreement between the algorithms.The relatively large discrepancies observed for $\rho_W$ at $N=80$ and $N=100$ may reflect the larger
finite-width variability under Minimal-VI.

\begin{figure}[t]
\centering
\includegraphics[width=\linewidth]
{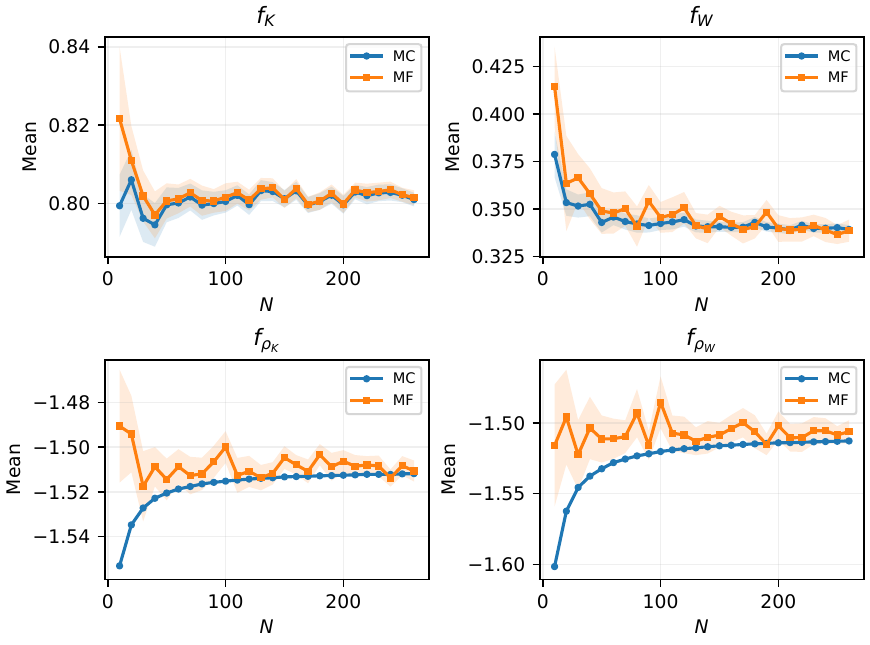}
\caption{Sample means $\overline X_N^{MC}(f)$ and $\overline X_N^{MF}(f)$ of the
terminal-time empirical observables. Shaded bands represent approximate pointwise $95\%$ confidence intervals for the corresponding expectations.}
\label{fig:empirical-averages}
\end{figure}

\paragraph{Stabilization of the empirical observables} Figure~\ref{fig:empirical-averages} shows the sample means of the empirical observables and their associated confidence intervals. At $N=260$, the MC and MF means are respectively
$0.80101$ and $0.80151$ for $f_K$, and $0.33930$ and $0.33864$ for $f_W$. These values differ from their initial expectations, approximately $1.03$ and $0.160$, respectively. The scale observables also exhibit increasing agreement, although the MF estimates remain more variable. At $N=260$, the confidence intervals
of the two algorithms overlap for all four observables.

\begin{figure}[t]
\centering
\includegraphics[width=\linewidth]
{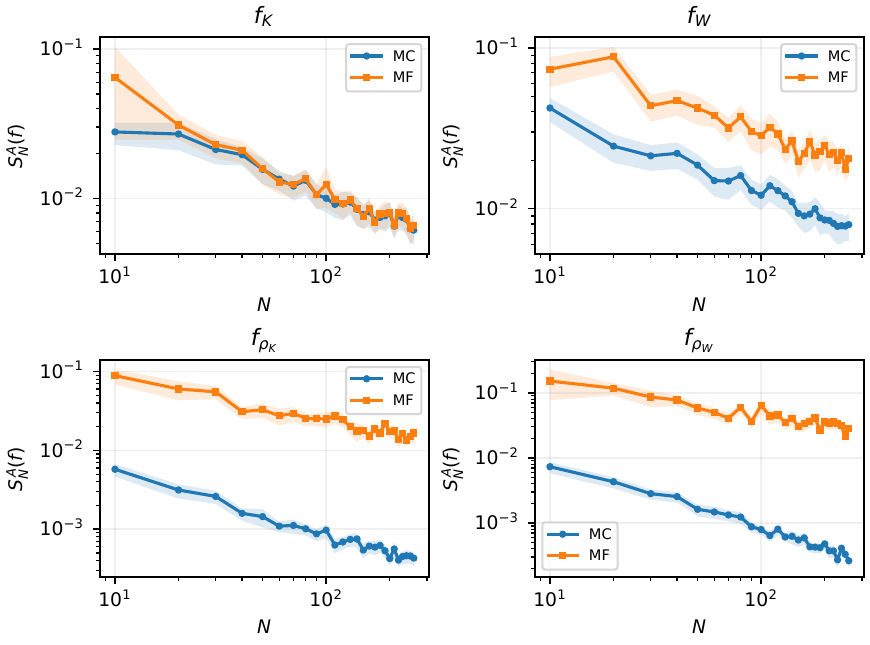}
\caption{Sample standard deviations $S_N^A(f)$
on logarithmic scales. Shaded bands represent
pointwise $95\%$ bootstrap confidence intervals.}
\label{fig:empirical-fluctuations}
\end{figure}

\paragraph{Finite-width fluctuations}
We examine the across-repetition sample standard deviation defined, for $A\in\{MF,MC\}$ as 
\begin{equation}
S_N^A(f)=
\bigg(\frac1{R-1}\sum_{s=1}^R
\big(X_{N,s}^A(f)-\overline X_N^A(f)\big)^2
\bigg)^{1/2}.
\end{equation}
To characterize its decay with increasing network width, we consider the power-law approximation
\begin{equation}
S_N^A(f)\approx C_f^A N^{-\beta_f^A},
\label{eq:fluctuation-power-law}
\end{equation}
where $\beta_f^A$ is estimated as the negative slope of a least-squares regression of $\log S_N^A(f)$ against $\log N$. The reference exponent $1/2$ corresponds to the classical fluctuation scale in mean-field particle systems. Figure~\ref{fig:empirical-fluctuations} shows the sample standard deviations, while Table~\ref{tab:fluctuation-rates} reports the estimated exponents over all 26 network widths. Pointwise confidence intervals for the standard deviations and confidence intervals for the exponents are obtained using 5,000 nonparametric
bootstrap resamples of the paired realizations within each network width. The MF exponent estimates are broadly compatible with the $N^{-1/2}$ reference rate, whereas the MC scale observables exhibit faster apparent decay. In particular, the estimated MC exponent for $f_{\rho_W}$ remains close to one across different
fitting intervals. At $N=260$, the MF standard deviations for $f_{\rho_K}$ and $f_{\rho_W}$ are approximately 39 and 108 times larger than their MC counterparts,
respectively. Shared Gaussian randomness in MF and deterministic initialization of the scale parameters are possible contributors to these differences.

\begin{table}[t]
\centering
\caption{Estimated fluctuation decay exponents
with $95\%$ bootstrap confidence intervals.}
\label{tab:fluctuation-rates}
\begin{tabular}{ccc}
\hline
Observable & MC & MF\\
\hline
$f_K$
& $0.514\,[0.469,0.558]$
& $0.636\,[0.493,0.718]$\\
$f_W$
& $0.508\,[0.463,0.554]$
& $0.456\,[0.409,0.502]$\\
$f_{\rho_K}$
& $0.789\,[0.741,0.835]$
& $0.538\,[0.481,0.587]$\\
$f_{\rho_W}$
& $1.022\,[0.974,1.067]$
& $0.511\,[0.407,0.586]$\\
\hline
\end{tabular}
\end{table}

\section{Conclusion}

In this work, we adapted the Minimal-VI training scheme to Bayesian convolutional neural networks by exploiting the mean-field structure of the expected-loss gradient. The resulting gradient estimator retains the leading-order contribution of the exact gradient while neglecting a higher-order covariance correction, thereby substantially reducing the computational cost of variational training. Numerical experiments on the NYU Depth v2 dataset demonstrate that Minimal-VI achieves substantial computational savings compared with standard Monte Carlo variational training, with a moderate degradation in predictive accuracy. In particular, the observed training speedups range from $12.9$ to $18.7$ across the matched experimental configurations. Additional experiments illustrate the potential of Minimal-VI for larger network widths and training sets, while highlighting that increasing the spatial dimensions of the convolutional kernels does not necessarily improve predictive performance in the considered shallow architecture. Furthermore, the decreasing paired discrepancies and concentration of the empirical observables provide numerical evidence consistent with a common mean-field limit for the two training schemes. Nevertheless, the algorithms exhibit substantially different finite-width fluctuation behavior, particularly for the variational scale parameters. These observations suggest that Minimal-VI may preserve the leading-order mean-field dynamics while modifying the fluctuations around the limiting process.
Although the numerical results do not establish convergence of the empirical measure processes or their associated fluctuation rates, they
motivate a rigorous investigation of both the limiting dynamics and the corresponding fluctuation processes, as well as extensions to more complex Bayesian neural architectures.

\section*{Acknowledgment}

The authors acknowledge the use of Claude (Anthropic) to assist in the implementation of the numerical simulation code, and ChatGPT (OpenAI) to assist in reformulating, improving the clarity of, and condensing the manuscript. The resulting code and text were carefully reviewed and verified by the authors, who retain full responsibility for the scientific content.

\bibliographystyle{IEEEtran} 
\bibliography{biblio}  
\end{document}